\documentclass[letterpaper]{article} 
\usepackage{aaai2027}  
\usepackage[hyphens]{url}  
\usepackage{graphicx} 
\usepackage{natbib}  
\usepackage{caption} 
\usepackage{algorithm}
\usepackage{algorithmic}
\usepackage{amsmath}
\usepackage{amssymb}

\usepackage{newfloat}
\usepackage{listings}
\DeclareCaptionStyle{ruled}{labelfont=normalfont,labelsep=colon,strut=off} 
\floatstyle{ruled}
\newfloat{listing}{tb}{lst}{}
\floatname{listing}{Listing}

\usepackage{booktabs}

\title{Risk-Budgeted Action Posterior Matching for Semi-Supervised 3D Medical Image Segmentation}
\author{
	Dechen Hao\textsuperscript{\rm 1},
	Jinfu Yang\textsuperscript{\rm 1,\rm 2}\corresponding,
	Shiyu Yan\textsuperscript{\rm 3},
	Fuji Fu\textsuperscript{\rm 1}
}

\affiliations{
	\textsuperscript{\rm 1}School of Information Science and Technology,
	Beijing University of Technology, Beijing, China\\
	\textsuperscript{\rm 2}Beijing Key Laboratory of Computational Intelligence and Intelligent System,
	Beijing University of Technology, Beijing, China\\
	\textsuperscript{\rm 3}Department of Mathematics,
	University of Regensburg, Regensburg, Germany\\
	dechenhao@emails.bjut.edu.cn, jfyang@bjut.edu.cn,\\
	Shiyu.Yan@stud.uni-regensburg.de, fufj@emails.bjut.edu.cn
}

\begin{document}

\maketitle
\begin{abstract}
Three-dimensional medical image segmentation is an important topic in computer-aided diagnosis. However, using unlabeled data effectively with limited annotations remains challenging, particularly for sparse foreground structures and weak boundaries. Existing semi-supervised segmentation methods often assess pseudo-label quality using confidence scores or uncertainty estimates. These scalar criteria provide limited guidance on the different costs of omission and false inclusion. In this paper, we propose Risk-Budgeted Action Posterior Matching (RBAPM), which formulates unlabeled supervision as a class-conditional action decision problem. RBAPM estimates class-conditional action error statistics from labeled data and applies action-specific calibration to the false-inclusion and omission risks. It then infers an action-aware class posterior under a risk budget constraint, using the calibrated false-inclusion estimate to construct the inclusion cost. This mechanism assigns appropriate posterior mass to sparse foreground structures and weak boundaries while suppressing unreliable predictions. We further propose class-balanced posterior matching to supervise the student with the inferred posterior. Voxel weights account for risk estimation uncertainty and reliability, while class balancing reduces the influence of the background and large foreground structures. Experiments on multiple 3D medical image segmentation datasets under different annotation settings show that RBAPM effectively leverages unlabeled data and outperforms the evaluated semi-supervised methods.
\end{abstract}

\section{Introduction}

Three-dimensional medical image segmentation is fundamental to computer-aided diagnosis. Deep neural networks have substantially improved the automatic segmentation of organs and lesions, but they usually require large-scale voxel-wise annotations~\citep{ronneberger2015unet,cicek2016_3dunet,isensee2021nnunet}. Unlike annotations for natural images, annotations for 3D medical images require clinical experts to delineate target structures slice by slice. This process is expensive and time-consuming, and it is further complicated by ambiguous boundaries and inter-rater variability. Effective use of unlabeled data under limited annotation budgets is therefore an important problem in medical image segmentation.

Semi-supervised learning offers a practical way to reduce annotation costs. Existing methods commonly extend supervision to unlabeled samples through pseudo-labeling~\citep{tarvainen2017mean,sohn2020fixmatch,chen2021cps}, or enforce consistent predictions under input perturbations and different network states~\citep{yu2019uamt,luo2021dtc}. Recent medical imaging studies have also explored semantic interactions between labeled and unlabeled samples~\citep{huang2026bcsi,cao2025background}, uncertainty-aware supervision for lesion representation~\citep{assefa2025dycon,kumari2025ambiguity,zeng2025unco}, and label-efficient strategies based on general-purpose segmentation models or distribution alignment~\citep{huang2025knowsam,xu2025gmabs,zhang2026medsmile,huang2026semigda}.

\begin{figure}[t]
	\centering
	\includegraphics[width=\columnwidth]{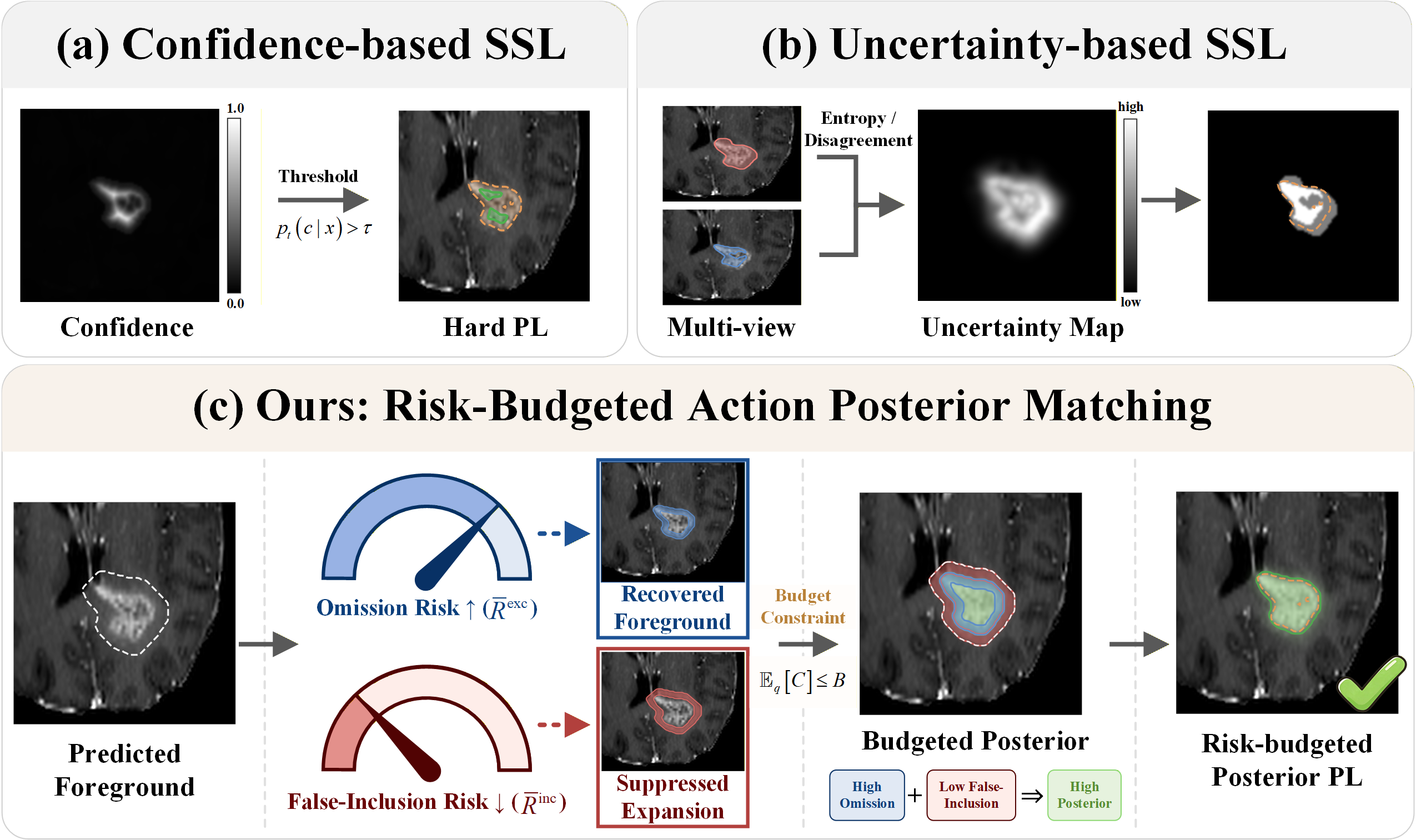}
	\caption{Comparison of pseudo-labeling paradigms: (a) confidence
		filtering, (b) uncertainty weighting, and (c) RBAPM, which applies
		action-specific risk calibration and infers an action-aware class
		posterior under a risk budget constraint.}
	\label{fig:paradigms}
\end{figure}

Despite this progress, semi-supervised 3D medical image segmentation remains sensitive to foreground sparsity and weak boundaries. Lesions and small organs often occupy only a small fraction of a volume and exhibit low local contrast and substantial morphological variability. With few labeled samples, a model tends to fit the background and large structures first, producing a class bias. Because supervision on unlabeled data is usually derived from teacher-generated pseudo-labels or consistency targets, this early bias can further reduce the recall of small foreground structures and impair boundary localization. Most existing methods assess pseudo-supervision using confidence, predictive entropy, or consistency. However, these scalar quantities do not account for the different consequences of omitting a true target and falsely including background voxels~\citep{assefa2025dycon,kumari2025ambiguity,
	zeng2025unco,liu2025confidence}. As illustrated in
Figures~\ref{fig:paradigms}(a) and~\ref{fig:paradigms}(b), confidence filtering and uncertainty weighting can suppress unreliable predictions, but neither explicitly distinguishes false inclusion from omission. A high-confidence background prediction may still hide a true foreground region, and the resulting error can accumulate during self-training.

To address this problem, we propose Risk-Budgeted Action Posterior Matching (RBAPM), which formulates unlabeled supervision as a
class-conditional action decision problem. RBAPM first estimates class-conditional action error statistics online from the labeled
branch. A class-conditional prediction state indexes the corresponding false-inclusion and omission risks, which are subsequently
calibrated using action-specific rules. The false-inclusion risk is calibrated conservatively using an upper confidence bound and
teacher-student disagreement, whereas the omission risk  incorporates a reliability-dependent teacher signal when statistical
support is limited. The calibration accounts for estimation uncertainty and reliability, limiting overconfidence caused by spatially correlated voxels.

RBAPM then constructs a calibrated inclusion cost from the corrected false-inclusion estimate. Class-conditioned residual offsets estimated
from labeled data adjust the baseline of a voxel-wise scalar risk budget. Under this constraint, RBAPM infers an action-aware class
posterior. When the constraint is active, it reduces the posterior mass assigned to classes with high inclusion costs. This constrained inference supports omission recovery and false-inclusion control without relying on a fixed confidence threshold.

Finally, the action-aware class posterior supervises the student network. A class-balanced posterior matching objective prevents background voxels and large foreground structures from dominating the gradient on unlabeled data. Its voxel-wise weights depend on risk-estimation uncertainty and reliability, limiting the influence of states with insufficient statistical support.

Our main contributions are as follows:
\begin{itemize}
    \item We propose class-conditional action risk estimation, which
    estimates class-conditional inclusion and exclusion errors from labeled data and applies action-specific calibration. The resulting calibrated risks guide the construction of supervision targets for unlabeled voxels.
	\item We formulate an action-aware class posterior under a risk budget constraint. The calibrated false-inclusion estimate defines the inclusion cost, while class-conditioned residual offsets calibrate the budget. The resulting inference balances omission recovery and false-inclusion control.
	\item We propose class-balanced posterior matching, which assigns voxel weights based on the posterior uncertainty and risk-estimation reliability. This objective reduces gradient dominance by the background and large structures.
	\item Experiments on three public benchmarks and an in-house EAT dataset
	under the 10\% and 20\% labeled-data settings demonstrate the
	effectiveness of RBAPM in improving segmentation performance and
	reducing omission and false-inclusion errors.
\end{itemize}

\section{Related Work}

\subsection{Semi-Supervised Medical Image Segmentation}

Semi-supervised medical image segmentation trains a model jointly on a small labeled set and a large unlabeled set. Most existing methods rely on pseudo-labeling or consistency regularization. Pseudo-labeling generates supervision for unlabeled samples from model predictions, whereas consistency regularization enforces agreement under input or network perturbations, or across multiple predictive views~\citep{tarvainen2017mean,sohn2020fixmatch,chen2021cps,yu2019uamt,luo2021dtc}. Recent methods improve the use of unlabeled data through semantic interaction between labeled and unlabeled streams~\citep{huang2026bcsi,cao2025background} and uncertainty-aware modulation of supervision~\citep{assefa2025dycon,kumari2025ambiguity,zeng2025unco}. Other studies incorporate external priors or distribution alignment to extend the sources of supervision~\citep{huang2025knowsam,xu2025gmabs,huang2026semigda}. Although these methods make pseudo-supervision more effective, their performance still depends strongly on the quality of the supervision target. An incorrect inclusion can cause a pseudo-label to expand into surrounding regions. In contrast, an incorrect exclusion removes true target voxels from supervision and weakens learning for foreground regions.

\subsection{Pseudo-Label Reliability}

Pseudo-label reliability is commonly evaluated using confidence, predictive uncertainty, or model disagreement. These estimates are then used to select or correct supervision on unlabeled data~\citep{yu2019uamt,zeng2025unco,zeng2025pick}. Recent work in semi-supervised segmentation has also introduced mutual learning with reliable pseudo-labels, uncertainty co-estimation, and evidential distribution modeling to improve reliability estimates in difficult regions~\citep{zeng2025unco,mai2026dirichlet,zeng2025pick}. However, background bias around a small lesion can produce both high-confidence omissions and foreground expansion. When a network is overconfident, the maximum class probability alone cannot reliably separate correct from incorrect predictions~\citep{liu2025confidence,mai2026dirichlet}. A single scalar reliability score therefore cannot account for the
different consequences of excluding a true foreground voxel and including an erroneous foreground voxel. RBAPM formulates pseudo-supervision as class-conditional inclusion and exclusion actions and applies action-specific calibration to their false-inclusion and omission risks, respectively. The calibrated risks define the action risk advantage, while the calibrated inclusion cost is then used to infer an action-aware class posterior under a risk budget constraint.

\section{Method}

\subsection{Problem Formulation}

Let the labeled and unlabeled datasets be $\mathcal D_l=\{(X_i^l,Y_i^l)\}_{i=1}^{N_l}$ and $\mathcal D_u=\{X_j^u\}_{j=1}^{N_u}$, respectively. An input volume is denoted by $X\in\mathbb R^{M\times D\times H\times W}$, where $M$ is the number of input channels and $D$, $H$, and $W$ are the spatial dimensions. Let $\Omega$ be the voxel grid and $x\in\Omega$ a voxel location. We define the complete class set as $\mathcal G=\{0,\ldots,C-1\}$ and the annotation map as $Y:\Omega\rightarrow\mathcal G$, where $C$ is the number of classes and $c=0$ denotes the background.

The student network $f_\theta$ outputs segmentation logits $a_\theta(x)\in\mathbb R^C$ and a signed distance field prediction $\hat d_\theta(x)$. Its class probability is $p_s(c\mid x)=\operatorname{softmax}(a_\theta(x))_c$.

The teacher network is denoted by $f_{\bar\theta}$. Its parameters are updated by an exponential moving average (EMA) of the student parameters as $\bar\theta\leftarrow\mu_t\bar\theta+(1-\mu_t)\theta$. Here, $\mu_t\in[0,1]$ is the EMA decay rate. The teacher probability is $p_t(c\mid x)=\operatorname{softmax}(a_{\bar\theta}(x))_c$.

Conventional pseudo-labeling directly converts teacher predictions into hard or soft pseudo-labels. In class-imbalanced medical image segmentation, low-prevalence
foreground structures may receive unreliable or overconfident background predictions \citep{assefa2025dycon,liu2025confidence}. Repeated use of these predictions as supervision can reinforce the initial model bias.

We formulate supervision on unlabeled data as a class-conditional action decision. For a voxel $x$ and class $c\in\mathcal G$, we define two actions:
\begin{itemize}
    \item $\operatorname{include}(c,x)$: include voxel $x$ in the training target for class $c$;
    \item $\operatorname{exclude}(c,x)$: exclude voxel $x$ from the training target for class $c$.
\end{itemize}

The risk of inclusion is assigning a non-$c$ voxel to class $c$, which
constitutes false inclusion. The risk of exclusion is omitting a true
class-$c$ voxel. We apply action-specific calibration to these risks and
use the calibrated estimates to construct an action-aware class posterior
$q(c\mid x)$ on unlabeled voxels. This posterior is used as the
supervision target for the student.

\begin{figure*}[t]
    \centering
    \includegraphics[width=\textwidth]{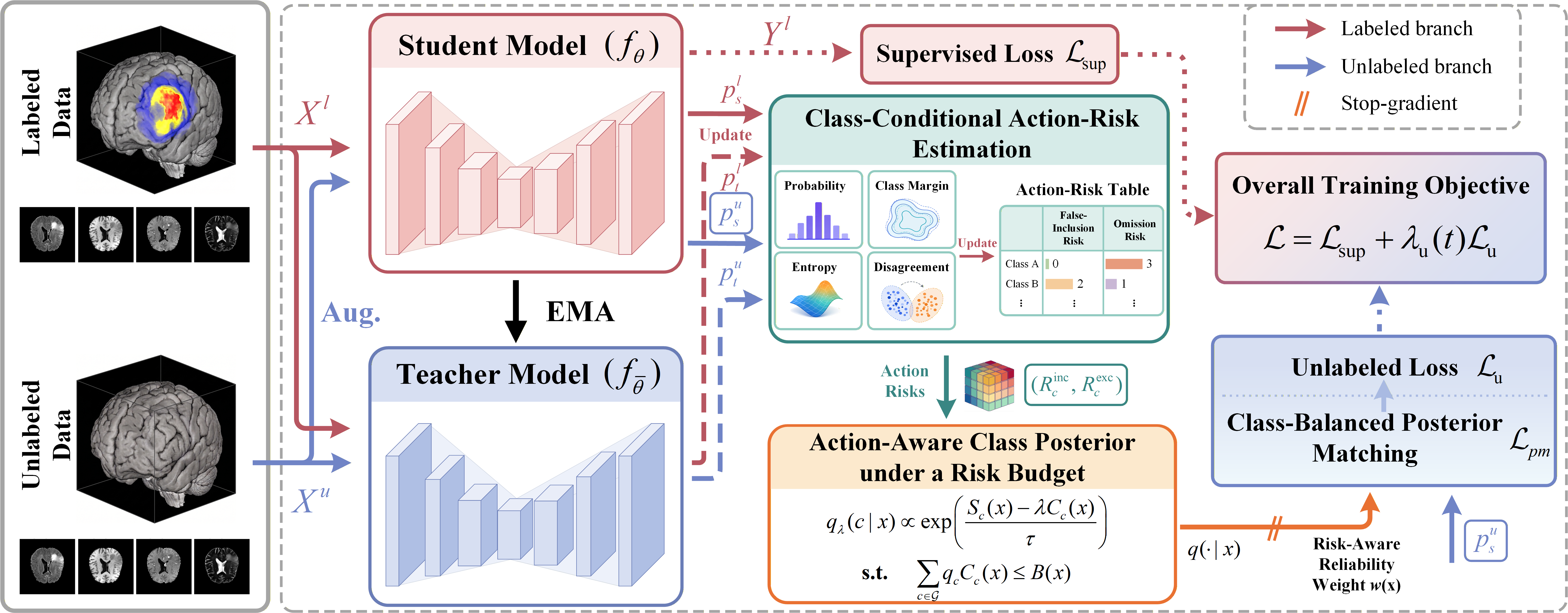}
	\caption{Overview of RBAPM. The labeled branch (red) updates
	class-conditional action error statistics for action-specific risk
	calibration. Using the calibrated risks, the unlabeled branch (blue)
	infers an action-aware class posterior under a risk budget constraint. The resulting posterior supervises the student through class-balanced posterior matching.}
    \label{fig:framework}
\end{figure*}

Figure~\ref{fig:framework} presents the overall RBAPM framework.
RBAPM follows the Mean Teacher architecture~\citep{tarvainen2017mean}.
The labeled branch estimates class-conditional action errors.
On unlabeled voxels, the calibrated risks guide posterior inference
under a budget on expected inclusion cost. The resulting posterior
supervises the student through class-balanced posterior matching.

\subsection{Class-Conditional action risk Estimation}

For class $c$, the raw conditional action risks are
\begin{equation}\small
	\begin{aligned}
		\bar R_c^{\mathrm{inc}}(z)
		&=\mathbb P_w\bigl(Y(x)\neq c\mid z_c(x)=z\bigr),\\
		\bar R_c^{\mathrm{exc}}(z)
		&=\mathbb P_w\bigl(Y(x)=c\mid z_c(x)=z\bigr),
	\end{aligned}
	\label{eq:action_risks}
\end{equation}
where $z_c(x)$ is the class-conditional prediction state for class $c$ at voxel $x$, and $\mathbb P_w$ denotes class-balanced weighted statistics. The two terms quantify complementary errors under the same weighted
conditional distribution. Their empirical estimates undergo
action-specific calibration before posterior inference.

The class-conditional prediction state is
\begin{equation}\small
	\begin{split}
		z_c(x)=\bigl(&b_p(p_t(c\mid x)),\ b_m(m_t(c,x)),\\
		&b_h(H_t(x)),\ b_d(d_{ts}(c,x))\bigr),
	\end{split}
	\label{eq:state}
\end{equation}
where $b_p$, $b_m$, $b_h$, and $b_d$ are binning functions for the teacher probability, class margin, predictive entropy, and teacher--student disagreement, respectively. Their exact definitions and binning schemes are provided
in the appendix.

On the labeled branch, class $c$ and prediction state $z$ index an
action risk table. For each class--state pair $(c,z)$, we estimate
the inclusion and exclusion error means from the total weighted count
$N_{c,z}$ and the corresponding weighted error counts
$E_{c,z}^{\mathrm{inc}}$ and $E_{c,z}^{\mathrm{exc}}$. Class-balanced
weighting limits the contribution of abundant negative samples to
these estimates.

The action risk table is initialized using a uniform class prior and a
prior pseudo-count $n_0$. Its statistics are updated online with
exponentially decayed batch counts:
$N_{c,z}\leftarrow\rho_nN_{c,z}+\Delta N_{c,z}$ and
$E_{c,z}^{a}\leftarrow\rho_nE_{c,z}^{a}+\Delta E_{c,z}^{a}$, where
$a\in\{\mathrm{inc},\mathrm{exc}\}$. To reduce repeated counting of
spatially correlated voxels, the action support $s_{c,z}^{a}$ is counted
once when an independent training sample reaches state $(c,z)$. The
effective support is
$n_{c,z}^{\mathrm{eff},a}=n_0+s_{c,z}^{a}$, and the corresponding
variance is
$(\sigma_{c,z}^{a})^2=
\mu_{c,z}^{a}(1-\mu_{c,z}^{a})/
(n_{c,z}^{\mathrm{eff},a}+1)$. An unseen state uses the prior mean and
has zero reliability. Detailed initialization and update rules are
provided in the appendix.

If the false-inclusion risk is underestimated, class $c$ may receive too much posterior mass at a non-$c$ voxel. We therefore compute an upper confidence bound using the estimated standard deviation:
\begin{equation}\small
    U_c^{\mathrm{inc}}(x)=
    \Pi_{[0,1]}\left(
    \mu_{c,z}^{\mathrm{inc}}+
    \kappa\sigma_{c,z}^{\mathrm{inc}}
    \right),
    \quad z=z_c(x),
\end{equation}
where $\kappa$ is the upper confidence bound coefficient and
$\Pi_{[a,b]}(u)=\min(\max(u,a),b)$ is the interval projection operator. When the teacher and student disagree on class $c$, we use a more conservative false-inclusion estimate:
\begin{equation}\small
    R_c^{\mathrm{inc}}(x)=
    \Pi_{[0,1]}\left(
    U_c^{\mathrm{inc}}(x)+\beta_d d_{ts}(c,x)
    \right),
    \label{eq:corrected_inclusion}
\end{equation}
where $\beta_d$ controls the disagreement correction.

The omission risk is calibrated according to the reliability of the exclusion-risk estimate. We first define $\rho_{c,z}^{\mathrm{exc}}=
s_{c,z}^{\mathrm{exc}}/(s_{c,z}^{\mathrm{exc}}+s_{\min}^{\mathrm{exc}})$, where $s_{\min}^{\mathrm{exc}}$ sets the support scale. The
calibrated omission risk is
\begin{equation}\small
\begin{split}
    R_c^{\mathrm{exc}}(x)=
    &\rho_{c,z}^{\mathrm{exc}}\mu_{c,z}^{\mathrm{exc}}
    +(1-\rho_{c,z}^{\mathrm{exc}})
    \frac{\mu_{c,z}^{\mathrm{exc}}+p_t(c\mid x)}{2}.
\end{split}
\label{eq:omission_estimate}
\end{equation}

With sufficient statistical support, this estimate relies primarily on historical errors. With insufficient support, it retains a local teacher signal for potential foreground voxels. The reliability of the false-inclusion estimate is defined analogously as $\rho_{c,z}^{\mathrm{inc}}=
s_{c,z}^{\mathrm{inc}}/
(s_{c,z}^{\mathrm{inc}}+s_{\min}^{\mathrm{inc}})$.
The risk-estimation reliability is $\rho_c(x)=\min(\rho_{c,z}^{\mathrm{inc}}, \rho_{c,z}^{\mathrm{exc}})$, where $z=z_c(x)$. Because the two risks undergo different calibration, the resulting estimates are not required to sum to one.

\subsection{Action-Aware Class Posterior under a Risk Budget}

The action risk advantage of class $c$ at voxel $x$ is
\begin{equation}\small
    D_c(x)=\Pi_{[-B_r,B_r]}\left[
    \ell_\epsilon\bigl(R_c^{\mathrm{exc}}(x)\bigr)-
    \ell_\epsilon\bigl(R_c^{\mathrm{inc}}(x)\bigr)
    \right],
    \label{eq:risk_advantage}
\end{equation}
where $B_r>0$ bounds the action risk advantage and
$\ell_\epsilon(u)=
\log\!\bigl(\Pi_{[\epsilon,1-\epsilon]}(u)/
[1-\Pi_{[\epsilon,1-\epsilon]}(u)]\bigr)$
is a bounded logit transform. $D_c(x)$ is large when excluding
class $c$ carries a high omission risk and including it carries a
low false-inclusion risk.

Let $\pi_c$ be the voxel-level prior of class $c$ in the labeled data:
\begin{equation}\small
    \pi_c=
    \frac{
    \sum_{(X,Y)\in\mathcal D_l}\sum_{x\in\Omega}
    \mathbb I[Y(x)=c]}
    {\sum_{(X,Y)\in\mathcal D_l}\sum_{x\in\Omega}1}.
\end{equation}

The prior-calibrated teacher signal is
$e_c(x)=B_e\tanh\!\left(
[\ell_\epsilon(p_t(c\mid x))-\ell_\epsilon(\pi_c)]/B_e
\right)$, where $B_e>0$ bounds the signal. This term measures the log-odds deviation of the teacher probability from the class prior. It allows local predictions for low-prevalence classes to remain informative after prior calibration. The class decision score is $S_c(x)=D_c(x)+\gamma e_c(x)$, where $\gamma$ weights the prior-calibrated teacher signal. This score represents the relative preference for assigning voxel $x$ to class $c$.

The risk budget constraint uses the calibrated false-inclusion risk as the inclusion cost. To prevent drift in the class proportions of the posterior, we introduce a class proportion calibration term $\eta_c$ that adjusts only the inclusion cost in the budget constraint. Let $m_c=\mathbb E_{x\in\Omega_u}[q(c\mid x)]$ be the posterior proportion of class $c$ on unlabeled voxels. Given a relative tolerance $r_m$ and an absolute tolerance $a_m$, the target interval
is defined by
$l_c=\max((1-r_m)\pi_c-a_m,0)$ and
$u_c=\min((1+r_m)\pi_c+a_m,1)$.

The calibration term is updated according to the deviation of $m_c$ from this interval:
\begin{equation}\small
\begin{split}
    \eta_c\leftarrow\eta_c+\zeta\bigl(
    &\max(l_c-m_c,0)
    -\max(m_c-u_c,0)\bigr),
\end{split}
\label{eq:eta_update}
\end{equation}
where $[v]_+=\max(v,0)$ and $\zeta$ is the update step size. We initialize $\eta_c^{(0)}=0$ for all classes and fix the background term to $\eta_0=0$. At each iteration, the calibration term from the previous iteration is used to construct the inclusion cost and infer the current posterior. The term is then updated using the current posterior proportion and used in the next iteration.

The budget-adjusted inclusion cost is
\begin{equation}\small
    C_c(x)=\Pi_{[0,1]}\left(
    R_c^{\mathrm{inc}}(x)-\lambda_b\eta_c
    \right),
    \label{eq:inclusion_cost}
\end{equation}
where $\lambda_b$ weights class proportion calibration in the budget. If the posterior proportion of a foreground class is below the target interval, $\eta_c$ increases and reduces its inclusion cost. If the proportion exceeds the interval, $\eta_c$ decreases and raises the cost. This calibration affects only the risk budget constraint and does not alter the class decision score directly.

The class-conditioned residual offset is estimated from conservative inclusion-risk statistics on labeled data. For a labeled voxel $x$ with
ground truth class $y=Y(x)$, the pointwise residual is
\begin{equation}\small
    r_{\mathrm{ex}}(x)=
    \left[
    U_y^{\mathrm{inc}}(x)-
    \min_{k\in\mathcal G}U_k^{\mathrm{inc}}(x)
    \right]_+.
    \label{eq:point_residual}
\end{equation}

This residual measures the gap between the conservative inclusion-risk estimate of the ground truth class and the lowest estimate among the candidate classes. A large residual suggests that a budget anchored only to the minimum conservative estimate may be overly restrictive for the ground truth class.

Because prediction difficulty can vary across classes, we compute $\Delta_c=\operatorname{Quantile}_{\alpha_b}
\bigl(\{r_{\mathrm{ex}}(x):Y(x)=c\}\bigr)$, where $\alpha_b\in[0,1]$ is the calibration quantile. The residual
distributions are accumulated with exponential decay. We initialize $\Delta_c^{(0)}=0$ and retain its previous value when class $c$ has no valid residual sample.

The risk budget upper bound for voxel $x$ is
\begin{equation}\small
    B(x)=\max\left(
    \epsilon_b,
    \min_{c\in\mathcal G}\left[C_c(x)+\Delta_c\right]
    \right)+m_b,
    \label{eq:budget}
\end{equation}
where $\epsilon_b$ is the budget floor and $m_b$ is the budget margin.
The class-conditioned offset $\Delta_c$ is estimated from labeled
residuals in the inclusion-risk upper bound space. Each
$C_c(x)+\Delta_c$ provides a candidate budget baseline, and their lower
envelope is lower-bounded by $\epsilon_b$ and increased by $m_b$ to
obtain $B(x)$. Thus, $B(x)$ is a single voxel-wise scalar budget shared
across candidate classes; $\Delta_c$ does not define a separate
feasibility constraint for each class.

Given $S_c(x)$, $C_c(x)$, and $B(x)$, the action-aware class posterior is determined by the entropy-regularized problem
\begin{equation}\small
\begin{aligned}
    q^*(\cdot\mid x)=
    \underset{q\in\Delta^{C-1}}{\arg\max}\quad
    &\sum_{c\in\mathcal G}q_cS_c(x)+\tau H(q)\\
    \text{s.t.}\quad
    &\sum_{c\in\mathcal G}q_cC_c(x)\leq B(x),
\end{aligned}
\label{eq:posterior_problem}
\end{equation}
where $H(q)=-\sum_{c\in\mathcal G}q_c\log q_c$ is the entropy regularizer, $\Delta^{C-1}$ is the $C$-class probability simplex, and $\tau>0$ is the posterior temperature. The Lagrangian solution is
\begin{equation}\small
    q_\lambda(c\mid x)=
    \frac{
    \exp\left((S_c(x)-\lambda C_c(x))/\tau\right)}
    {\sum_{k\in\mathcal G}
    \exp\left((S_k(x)-\lambda C_k(x))/\tau\right)},
    \quad c\in\mathcal G,
    \label{eq:posterior_solution}
\end{equation}
where $\lambda\geq0$ is the Lagrange multiplier for the risk budget constraint. If the unconstrained posterior obtained with $\lambda=0$ satisfies the budget, it is used directly. Otherwise, a one-dimensional search finds the value of $\lambda$ that satisfies the constraint. When the constraint is active, the posterior assigns less mass to higher-cost classes relative to lower-cost classes.

\subsection{Class-Balanced Posterior Matching and Training Objective}

The action-aware class posterior $q(c\mid x)$ provides a soft supervision target for each unlabeled voxel. A voxel-wise risk-aware reliability weight $w(x)$ modulates the supervision strength. The risk-estimation uncertainty under the current posterior is
\begin{equation}\small
    U_q(x)=\sqrt{
    \sum_{c\in\mathcal G}q(c\mid x)
    \left(\sigma_c^{\mathrm{inc}}(x)\right)^2},
    \label{eq:posterior_uncertainty}
\end{equation}
where $\sigma_c^{\mathrm{inc}}(x)$ is the standard deviation of the false-inclusion risk for class $c$ in state $z_c(x)$. The corresponding posterior-weighted risk-estimation reliability is $\rho_q(x)=\sum_{c\in\mathcal G}q(c\mid x)\rho_c(x)$.
The voxel-wise weight is
\begin{equation}\small
    w(x)=
    \exp\left(-\frac{U_q(x)}{T_U}\right)
    \rho_q(x)^{\alpha_w},
    \label{eq:voxel_weight}
\end{equation}
where $T_U>0$ is the uncertainty temperature and $\alpha_w$ controls the decay induced by reliability. This weight reduces the supervision assigned to voxels with high uncertainty or low reliability, limiting the influence of unreliable pseudo-supervision.

The posterior matching loss for an unlabeled voxel is
$\ell_{\mathrm{pm}}(x)=
\operatorname{KL}\bigl(q(\cdot\mid x)\,\|\,p_s(\cdot\mid x)\bigr)$.

During backpropagation, $q(\cdot\mid x)$ and $w(x)$ are treated as fixed
supervision quantities.

We use class-balanced posterior matching to prevent the background and
large structures from dominating the unlabeled objective. For each
class, we define its effective matching mass as
$M_c^{\mathrm{pm}}=\sum_{x\in\Omega_u}q(c\mid x)w(x)$ and retain the
numerically active classes
$\mathcal A=\{c\in\mathcal G:M_c^{\mathrm{pm}}>\epsilon_m\}$, where
$\epsilon_m>0$ avoids division by a vanishing mass. The loss on
unlabeled voxels is
\begin{equation}\small
	\begin{split}
		\mathcal L_{\mathrm{pm}}
		=\frac{1}{|\mathcal A|}
		\sum_{c\in\mathcal A}
		\min\left(
		C_{\mathrm{bal}},
		\frac{
			\sum_{x\in\Omega_u}
			q(c\mid x)w(x)\ell_{\mathrm{pm}}(x)}
		{M_c^{\mathrm{pm}}}
		\right),
	\end{split}
	\label{eq:class_balanced_pm}
\end{equation}
where $C_{\mathrm{bal}}\geq1$ limits an individual class contribution.
The complete class set $\mathcal G$ includes the background. Normalizing
each class separately and then averaging the class terms prevents
classes with more voxels from dominating the objective. Numerical
details are provided in the appendix.

The supervised loss on the labeled branch is
\begin{equation}\small
\begin{split}
    \mathcal L_{\mathrm{sup}}=
    &\mathcal L_{\mathrm{CE}}^{\mathrm{bal}}
    +\mathcal L_{\mathrm{Dice}}
    +\lambda_{\mathrm{sdf}}^l\mathcal L_{\mathrm{sdf}}^l
    +\lambda_{\mathrm{eik}}^l\mathcal L_{\mathrm{eik}}^l,
\end{split}
\label{eq:supervised_loss}
\end{equation}
where $\mathcal L_{\mathrm{CE}}^{\mathrm{bal}}$ and $\mathcal L_{\mathrm{Dice}}$ are the class-balanced cross-entropy and Dice losses \citep{milletari2016vnet}. $\mathcal L_{\mathrm{sdf}}^l$ and $\mathcal L_{\mathrm{eik}}^l$ are the signed distance field regression loss \citep{luo2021dtc} and Eikonal regularization \citep{gropp2020igr} on labeled data. Their detailed definitions are provided in the appendix. The unlabeled branch uses class-balanced posterior matching, $\mathcal L_u=\mathcal L_{\mathrm{pm}}$.

Teacher predictions and online action risk statistics are unstable early
in training. We therefore increase unlabeled supervision progressively
using a ramp-up factor $r(t)$. At iteration $t$, the current labeled
mini-batch first updates the online action risk statistics, after which
its action-aware class posterior $q_t(c\mid x)$ is inferred. Let
$\Omega_l^t$ be its labeled voxel set,
$\Omega_{l,c}^t=\{x\in\Omega_l^t:Y(x)=c\}$, and
$\mathcal C_{\mathrm{fg}}^t=
\{c\in\mathcal G\setminus\{0\}:|\Omega_{l,c}^t|>0\}$.
For $\mathcal C_{\mathrm{fg}}^t\neq\varnothing$, the labeled foreground
action-posterior error is

\begin{equation}\small
	a_{\mathrm{fg}}(t)=
	\frac{1}{|\mathcal C_{\mathrm{fg}}^t|}
	\sum_{c\in\mathcal C_{\mathrm{fg}}^t}
	\mathbb E_{x\in\Omega_{l,c}^t}
	\left[1-q_t(c\mid x)\right].
	\label{eq:foreground_action_posterior_error}
\end{equation}

If no foreground class is present, $\mathcal C_{\mathrm{fg}}^t$ in
Eq.~\eqref{eq:foreground_action_posterior_error} is replaced by the set
of all classes present in the mini-batch. This class-balanced error
quantifies the probability mass not assigned to the ground truth classes
in the selected set. The training quality factor is
$Q(t)=\exp(-a_{\mathrm{fg}}(t)/T_a)$, where $T_a>0$ is the quality
temperature. We use
$\widetilde Q(t)=\min\bigl(1,\max(q_{\min},Q(t))\bigr)$
and define the final unlabeled-loss weight as
\begin{equation}\small
	\lambda_u(t)=
	\lambda_u^{\max}r(t)\widetilde Q(t).
	\label{eq:unlabeled_weight}
\end{equation}

A larger action-posterior error therefore assigns less weight to the
unlabeled branch.

The overall training objective is
\begin{equation}\small
    \mathcal L(\theta)=
    \mathcal L_{\mathrm{sup}}+
    \lambda_u(t)\mathcal L_u,
    \label{eq:overall_objective}
\end{equation}
where $\lambda_u(t)$ is the training weight of the unlabeled branch.

At iteration $t$, the labeled batch updates the action risk statistics
and class-conditioned residual offsets. Once the unlabeled branch is active, we infer its action-aware class posterior using $\eta^{(t-1)}$. We use this posterior to update $\eta^{(t)}$ and treat it as a fixed target when optimizing the student. The teacher is updated after the
student step. The complete training procedure is provided in the
appendix.

\section{Experiments}
\label{sec:experiments}

\begin{table}[t]
	\centering
	{\small
		\setlength{\tabcolsep}{1mm}
		\begin{tabular}{@{}lccccc@{}}
			\toprule
			Method & Label &
			\multicolumn{2}{c}{BraTS2019 (Mean)} &
			\multicolumn{2}{c}{MSD Heart} \\
			\cmidrule(lr){3-4}\cmidrule(lr){5-6}
			& ratio & Dice$\uparrow$ & HD95$\downarrow$
			& Dice$\uparrow$ & HD95$\downarrow$ \\
			\midrule
			Sup. Only & 10\%
			& $73.06_{4.89}$ & $33.36_{6.99}$
			& $75.05_{2.40}$ & $13.12_{5.53}$ \\
			DyCON & 10\%
			& $\underline{76.90}_{2.18}$ & $28.09_{10.70}$
			& $86.74_{3.25}$ & $7.55_{2.67}$ \\
			MetaSSL & 10\%
			& $75.84_{3.83}$ & $31.70_{10.28}$
			& $86.36_{2.78}$ & $\mathbf{6.94}_{0.91}$ \\
			DuCiSC & 10\%
			& $76.24_{2.82}$ & $32.02_{8.38}$
			& $\underline{87.10}_{3.79}$ & $7.81_{1.81}$ \\
			BCSI & 10\%
			& $75.80_{2.92}$ & $\underline{26.02}_{8.64}$
			& $86.93_{3.36}$ & $7.26_{1.51}$ \\
			RBAPM & 10\%
			& $\mathbf{79.50}_{1.92}$ & $\mathbf{15.54}_{7.86}$
			& $\mathbf{87.68}_{3.18}$ & $\underline{7.12}_{2.42}$ \\
			\midrule
			Sup. Only & 20\%
			& $76.02_{4.01}$ & $28.09_{4.99}$
			& $79.51_{2.31}$ & $10.59_{1.23}$ \\
			DyCON & 20\%
			& $79.02_{2.26}$ & $24.57_{4.31}$
			& $87.57_{2.57}$ & $\underline{6.39}_{1.63}$ \\
			MetaSSL & 20\%
			& $78.35_{2.76}$ & $\underline{20.60}_{4.84}$
			& $87.21_{2.82}$ & $6.73_{2.15}$ \\
			DuCiSC & 20\%
			& $\underline{79.40}_{2.22}$ & $21.27_{3.01}$
			& $\underline{88.24}_{1.52}$ & $7.17_{2.55}$ \\
			BCSI & 20\%
			& $78.25_{2.16}$ & $26.30_{7.14}$
			& $87.83_{1.80}$ & $6.86_{2.13}$ \\
			RBAPM & 20\%
			& $\mathbf{81.11}_{1.84}$ & $\mathbf{12.88}_{4.04}$
			& $\mathbf{88.76}_{2.17}$ & $\mathbf{5.98}_{1.36}$ \\
			\midrule
			Full Sup. & 100\%
			& $80.79_{0.98}$ & $22.89_{7.50}$
			& $89.18_{2.24}$ & $5.55_{1.94}$ \\
			\bottomrule
	\end{tabular}}
	\caption{Comparison on BraTS2019 and MSD Heart with 10\% and 20\%
		labeled data. BraTS2019 results are averaged over WT, TC, and ET
		and reported as means over five runs. For MSD Heart, results are
		averaged over five seeds within each fold and then across five folds.
		Subscripts denote standard deviations across runs for BraTS2019
		and across fold means for MSD Heart. Dice is in percent and HD95
		in voxels. Bold and underlined means indicate the best and
		second-best semi-supervised results, respectively.}
	\label{tab:main_results}
\end{table}

\subsection{Experimental Setup}

We evaluate RBAPM on three public benchmarks: BraTS2019
\citep{menze2015brats}, and two
Medical Segmentation Decathlon tasks: MSD Heart, and
MSD Brain Tumour \citep{antonelli2022msd}. We additionally use an
in-house dataset for epicardial adipose tissue (EAT) segmentation.
The main comparison uses nominal label ratios of 10\% and 20\%, with
the remaining training cases treated as unlabeled. Dice and the 95th percentile Hausdorff distance (HD95) are
the primary metrics. Dataset descriptions, data splits, preprocessing,
metric definitions, per-class BraTS2019 results, and complete results
on the remaining benchmarks are provided in the appendix.

\paragraph{Compared methods.}
We compare RBAPM with V-Net~\cite{milletari2016vnet} trained only on
the labeled subset (Sup. Only), DyCON~\cite{assefa2025dycon},
MetaSSL~\cite{zhao2026metassl}, DuCiSC~\cite{wu2025ducisc}, and
BCSI~\cite{huang2026bcsi}. V-Net trained with annotations from all
training cases is included as a fully supervised reference. At each
labeled-data ratio, all methods use the same data partitions,
preprocessing pipeline, and evaluation protocol. The fully supervised
reference is excluded when ranking the semi-supervised methods. Fully supervised V-Net and RBAPM use the same supervised loss $\mathcal L_{\mathrm{sup}}$ and training settings.

\paragraph{Implementation details.}
RBAPM was implemented in PyTorch~2.7.1 with a V-Net backbone and trained
on a workstation equipped with an AMD Ryzen 9 9950X CPU, 64~GB of system
memory, and two NVIDIA RTX 4090 GPUs (24~GB VRAM each). AdamW was used with a cosine learning rate
schedule from $2\times10^{-4}$ to $2\times10^{-5}$. Each GPU processed one labeled $96^3$ patch per step. Once unlabeled
supervision started, each GPU also processed one unlabeled patch of
the same size. Training ran for
100 epochs with 160 steps per epoch. Augmentation included random
cropping and flipping; the teacher used an unperturbed view, while the
student used intensity scaling and Gaussian noise with
$\mathrm{std}=0.1$. The EMA decay rate $\mu_t$ increased linearly from
$0.99$ to $0.995$ over the first 40 epochs and remained at $0.995$
thereafter. Unlabeled supervision started at epoch 24 and used a
50-epoch ramp-up. RBAPM used $\kappa=1.5$, $\tau=0.5$, $\lambda_u^{\max}=0.1$, and
$T_a=0.35$. The action risk statistics were initialized with a
pseudo-count of $n_0=64$ and updated with a decay rate of
$\rho_n=0.995$. We used the $\alpha_b=0.60$ quantile to estimate the
class-conditioned residual offsets.

\subsection{Comparison with State-of-the-Art Methods}

\paragraph{Quantitative results.}
Table~\ref{tab:main_results} shows that RBAPM achieves the highest Dice among semi-supervised methods across all four settings and the lowest HD95 in three. On BraTS2019, compared with Sup. Only, it increases mean Dice by 6.44/5.09 percentage points and reduces HD95 by 17.82/15.21 voxels at 10\%/20\% labeling. Against the best semi-supervised baseline for each metric, RBAPM gains 2.60/1.71 Dice points and reduces HD95 by 10.48/7.72 voxels. On MSD Heart, RBAPM exceeds DuCiSC in mean Dice by 0.58 and 0.52
percentage points at 10\% and 20\% labeling, respectively. Among the
semi-supervised methods, MetaSSL achieves the lowest mean HD95 at
10\% labeling, while RBAPM achieves the lowest at 20\%. Overall, these results support the effectiveness of RBAPM for foreground
segmentation under limited annotation. Its gains in enhancing
tumor (ET) further suggest an advantage in segmenting small foreground
structures; complete region-wise segmentation results are provided in the
appendix.

\begin{figure}[t]
	\centering
	\includegraphics[width=\columnwidth]{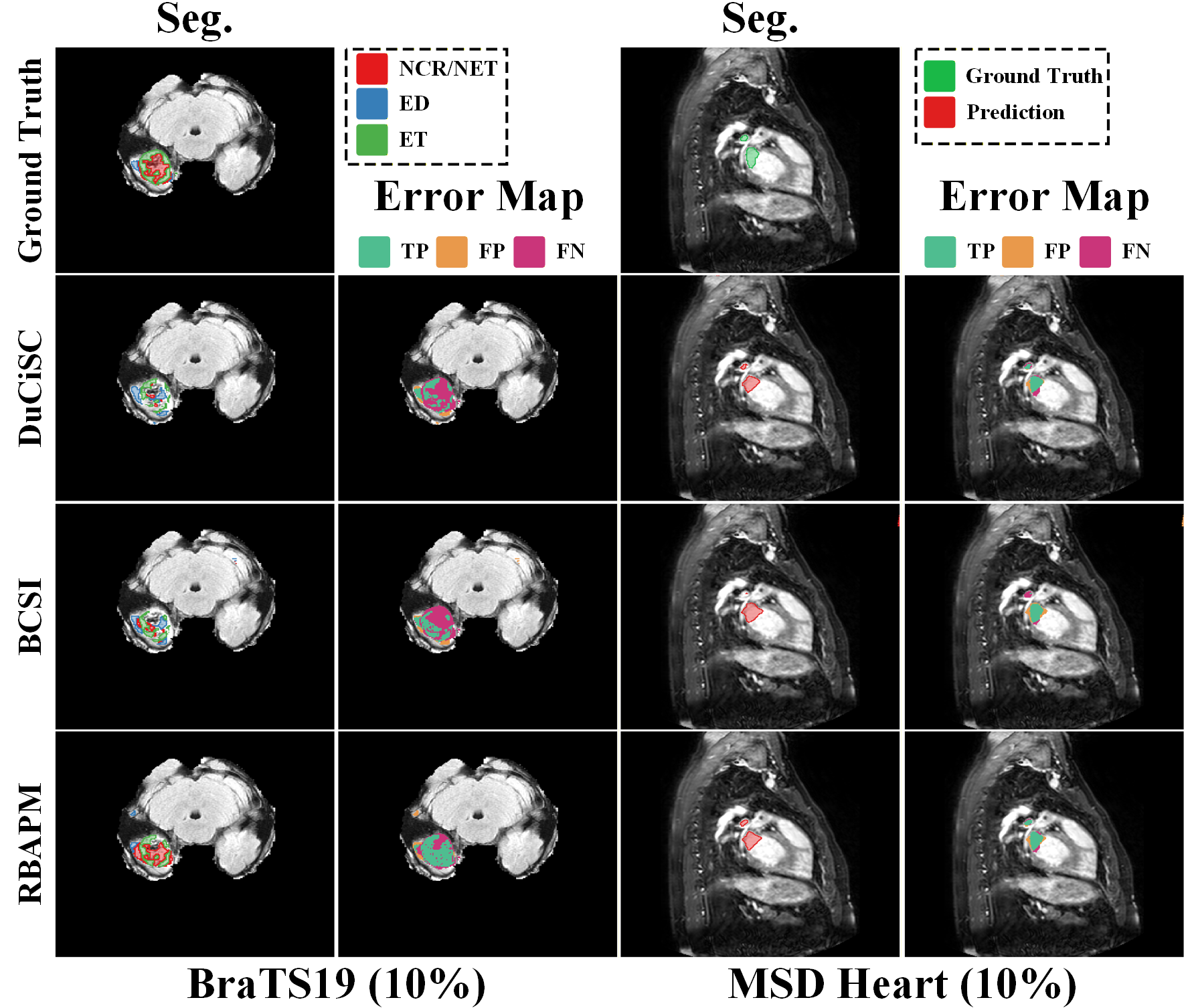}
	\caption{Qualitative comparison on BraTS2019 and MSD Heart with
		10\% labeled data.}
	\label{fig:qualitative_comparison}
\end{figure}

\paragraph{Qualitative comparison.}
Figure~\ref{fig:qualitative_comparison} compares RBAPM with DuCiSC, and BCSI. In these examples, RBAPM produces more complete
foreground regions and fewer visible omission and false-inclusion
errors, particularly around small structures and boundaries. Additional qualitative comparisons and failure-case analyses are
provided in the appendix, where we also discuss the limitations of RBAPM.

\begin{figure}[t]
	\centering
	\includegraphics[width=0.9\columnwidth]
	{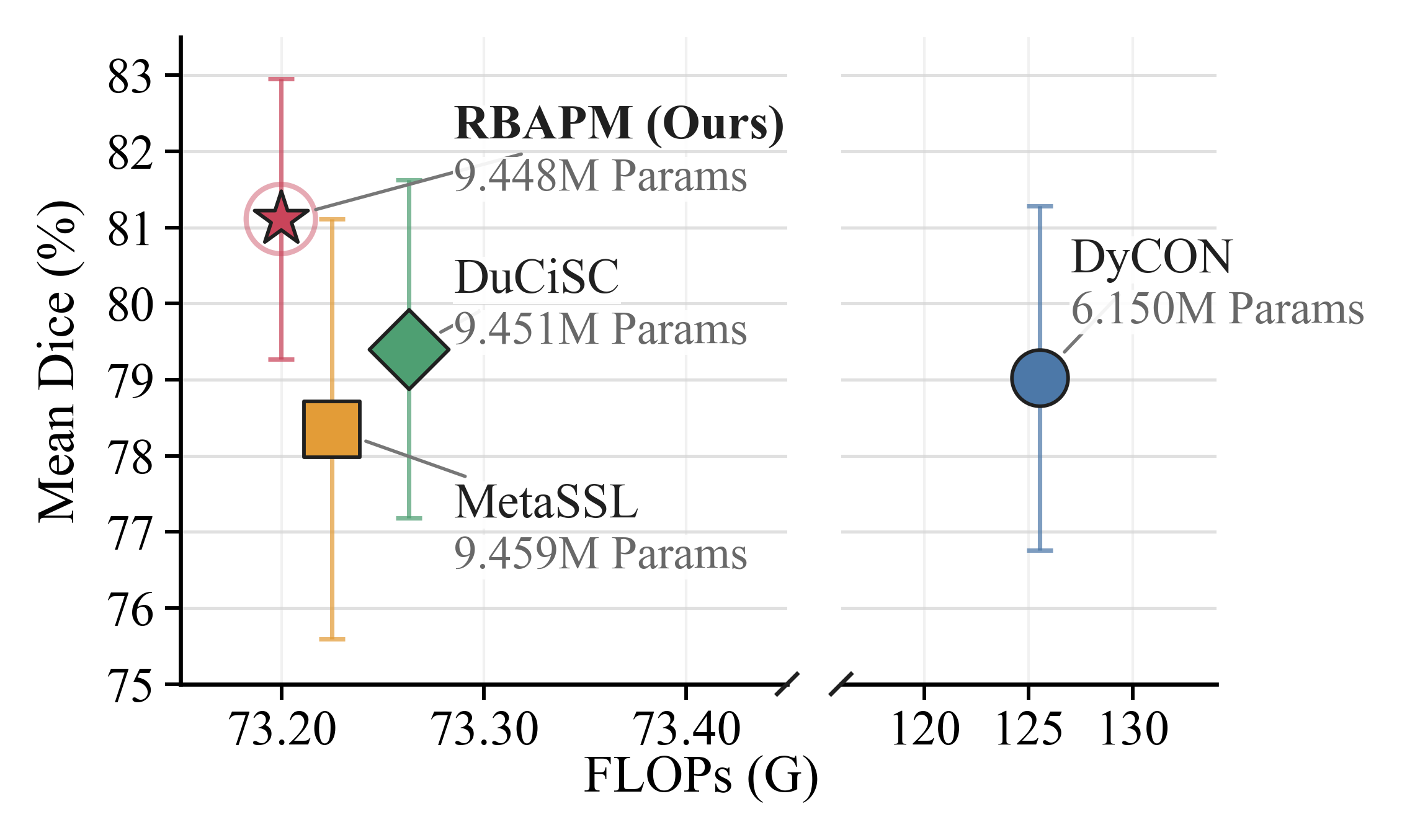}
	\caption{Accuracy complexity comparison on BraTS2019 with 20\%
		labeled data. Error bars denote standard deviations over five runs,
		and annotations give parameter counts. FLOPs are measured per $96^3$
		input patch.}
	\label{fig:accuracy_complexity}
\end{figure}

\paragraph{Computational complexity.}
Figure~\ref{fig:accuracy_complexity} shows that RBAPM achieves the
highest mean Dice with FLOPs and parameter counts comparable to MetaSSL
and DuCiSC. Although DyCON has fewer parameters, it requires
substantially more FLOPs. Thus, RBAPM improves segmentation accuracy
without increasing computation relative to the similarly sized
baselines.

\begin{figure}[t]
	\centering
	\includegraphics[width=0.96\columnwidth]{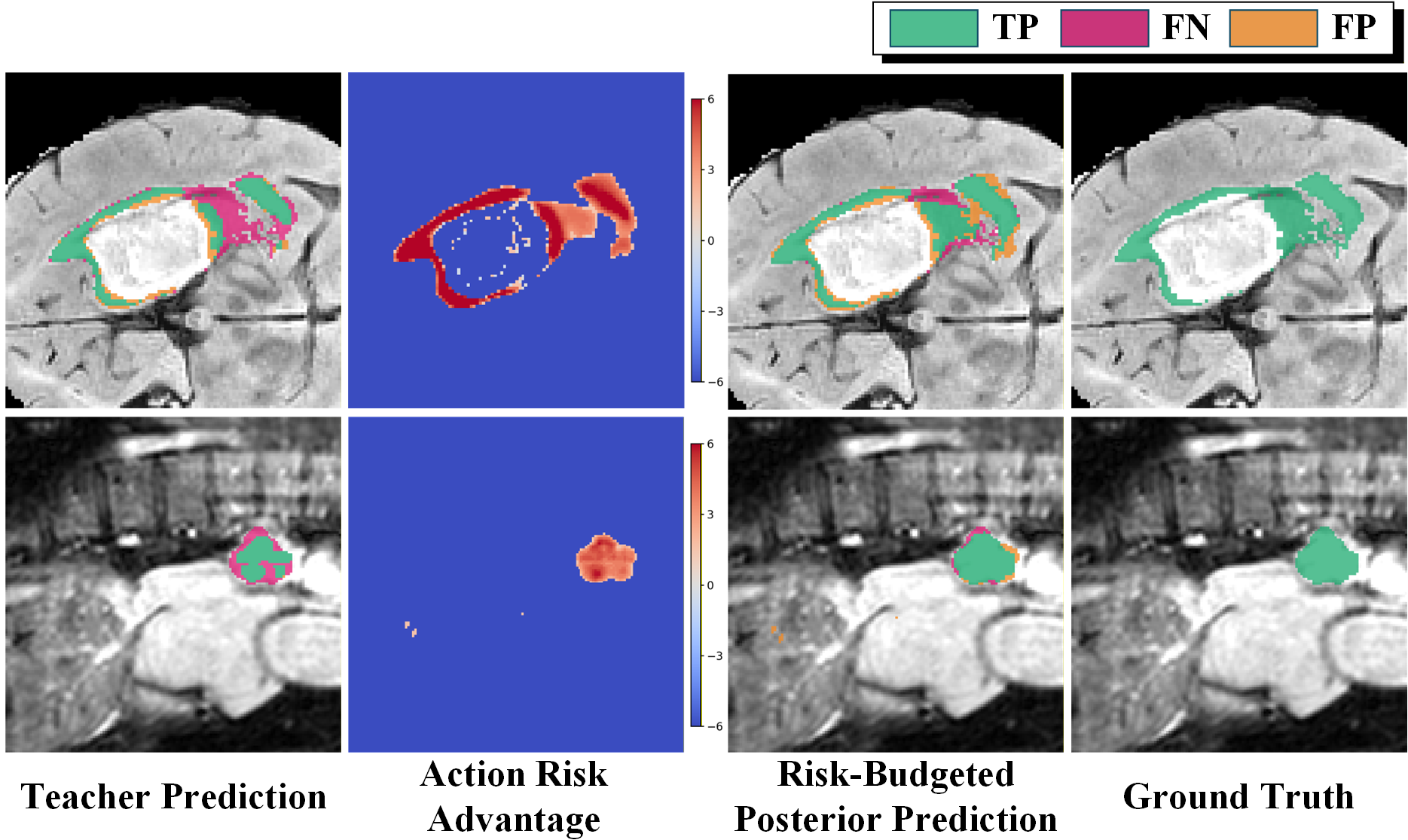}
	\caption{Qualitative analysis of risk-budgeted posterior correction on
		representative BraTS2019 cases.}
	\label{fig:posterior_correction}
\end{figure}

\paragraph{Qualitative analysis of posterior correction.}
Figure~\ref{fig:posterior_correction} presents two qualitative examples. The teacher predictions omit foreground voxels and contain isolated false positives. Compared with the teacher predictions, the risk-budgeted posterior predictions reduce visible omission regions while suppressing false-positive responses. The action risk advantage maps highlight regions where the estimated balance between calibrated omission and false-inclusion risks favors posterior correction. The correction is observed along lesion boundaries in the first example and within a small foreground lesion in the second. These examples qualitatively illustrate the intended behavior of posterior correction.

\subsection{Ablation Studies}

\paragraph{Leave-one-component-out analysis.}
Table~\ref{tab:leave_one_out} evaluates each component by removing it
from full RBAPM while keeping the remaining settings unchanged.
Removing action risk estimation yields the largest decrease in Dice
and raises omission from 18.70\% to 21.75\%. Removing the risk budget
has the largest effect on false inclusion, which increases from
18.74\% to 20.64\%. Without weighted posterior matching, HD95
increases from 12.88 to 15.10 voxels.

\begin{table}[t]
	\centering
	{\small
		\setlength{\tabcolsep}{1mm}
		\begin{tabular}{@{}lcccc@{}}
			\toprule
			Configuration
			& Dice$\uparrow$ & HD95$\downarrow$
			& Om.$\downarrow$ & FI$\downarrow$ \\
			\midrule
			Full RBAPM
			& $\mathbf{81.11}_{1.84}$ & $\mathbf{12.88}_{4.04}$
			& $\mathbf{18.70}_{2.40}$ & $\mathbf{18.74}_{2.23}$ \\
			w/o Action risk
			& $79.19_{2.78}$ & $16.65_{4.88}$
			& $21.75_{3.43}$ & $19.12_{3.59}$ \\
			w/o Risk budget
			& $79.86_{2.53}$ & $15.75_{4.63}$
			& $19.08_{3.07}$ & $20.64_{3.16}$ \\
			w/o Weighted PM
			& $80.41_{2.61}$ & $15.10_{4.41}$
			& $19.27_{2.94}$ & $19.46_{3.40}$ \\
			w/o Prop. calib.
			& $80.96_{2.16}$ & $13.55_{3.92}$
			& $18.88_{2.68}$ & $18.93_{2.73}$ \\
			w/o Quality factor
			& $80.94_{2.60}$ & $14.72_{4.09}$
			& $18.95_{3.12}$ & $19.10_{3.30}$ \\
			\bottomrule
	\end{tabular}}
\caption{Leave-one-component-out analysis on BraTS2019 with 20\%
	labeled data. Omission (Om.) and false inclusion (FI) are
	averaged over WT, TC, and ET. Dice, Om., and FI are in percent;
	HD95 is in voxels. Subscripts denote standard deviations over five
	runs. Bold indicates the best mean.}
	\label{tab:leave_one_out}
\end{table}

\paragraph{Cumulative component analysis.}
Table~\ref{tab:component_analysis} shows the results as components
are added to the supervised baseline. The configuration with action
risk estimation and the risk budget achieves 80.50\% Dice and
17.80 voxels HD95. With weighted posterior matching, Dice
reaches 80.87\% before class proportion calibration and the training
quality factor are added. This is close to the 81.11\% Dice of full
RBAPM, although HD95 remains higher (14.60 vs.\ 12.88 voxels).
Additional ablations and hyperparameter sensitivity analyses are
provided in the appendix.

\begin{table}[t]
	\centering
	{\small
		\setlength{\tabcolsep}{1mm}
		\begin{tabular}{@{}lcccc@{}}
			\toprule
			Stage
			& Dice$\uparrow$ & HD95$\downarrow$
			& Om.$\downarrow$ & FI$\downarrow$ \\
			\midrule
			Sup. Only
			& $76.02_{4.01}$ & $28.09_{4.99}$
			& $24.24_{4.48}$ & $22.65_{5.26}$ \\
			+ EMA
			& $77.75_{3.24}$ & $24.60_{5.22}$
			& $23.30_{4.00}$ & $21.01_{4.16}$ \\
			+ Action risk
			& $79.75_{2.71}$ & $20.70_{4.37}$
			& $19.50_{3.50}$ & $20.90_{3.26}$ \\
			+ Risk budget
			& $80.50_{2.93}$ & $17.80_{4.81}$
			& $19.40_{3.20}$ & $19.52_{3.81}$ \\
			+ Weighted PM
			& $80.87_{2.48}$ & $14.60_{3.76}$
			& $19.00_{2.97}$ & $19.19_{3.11}$ \\
			+ Prop. calib.
			& $80.94_{2.60}$ & $14.72_{4.09}$
			& $18.95_{3.12}$ & $19.10_{3.30}$ \\
			Full RBAPM
			& $\mathbf{81.11}_{1.84}$ & $\mathbf{12.88}_{4.04}$
			& $\mathbf{18.70}_{2.40}$ & $\mathbf{18.74}_{2.23}$ \\
			\bottomrule
	\end{tabular}}
	\caption{Cumulative component analysis on BraTS2019 with 20\%
		labeled data. Weighted PM combines voxel-wise weighting and
		class-balanced posterior matching. The final stage adds the
		training quality factor. Metrics and notation follow
		Table~\ref{tab:leave_one_out}.}
	\label{tab:component_analysis}
\end{table}

\section{Conclusion}

We presented Risk-Budgeted Action Posterior Matching (RBAPM) for
semi-supervised 3D medical image segmentation with limited labeled data.
RBAPM estimates class-conditional action error statistics and applies
action-specific calibration to the corresponding false-inclusion and
omission risks. The calibrated risks define the action risk advantage, while the
calibrated false-inclusion estimate defines the inclusion cost for
inferring an action-aware class posterior under a risk budget constraint. The resulting posterior supervises the student
through class-balanced posterior matching with voxel-wise uncertainty
and reliability weighting. Experiments on three public benchmarks and an in-house EAT dataset under
the 10\% and 20\% labeled-data settings show favorable overall performance relative to the
evaluated semi-supervised methods across overlap and boundary
metrics. The ablation results support the effectiveness of RBAPM in reducing
omission and false inclusion. Qualitative
examples further illustrate fewer omissions in small foreground
structures and along low-contrast boundaries. Overall, RBAPM provides a
risk-aware approach to constructing supervision from unlabeled data for
3D medical image segmentation with imbalanced class distributions.

\section*{Acknowledgments}
This work was supported in part by the Aeronautical Science Foundation of China under Grant (No.2024Z071075001); the National Natural Science Foundation of China under Grant (No. 62173010, No. 61973009).

\bibliography{aaai2027}

\section*{Technical Appendix}
\setcounter{secnumdepth}{2}
\appendix
\numberwithin{equation}{section}
\numberwithin{figure}{section}
\numberwithin{table}{section}
\numberwithin{algorithm}{section}

\noindent
This technical appendix complements the main paper with additional
methodological, experimental, and qualitative analyses.
Section~\ref{app:method_details} details the prediction-state
construction, online action-error estimation, posterior matching,
loss functions, and training procedure, while
Section~\ref{app:experimental_protocol} describes the datasets,
data splits, preprocessing, and evaluation protocol.
Section~\ref{app:quantitative_results} reports extended quantitative
results, Section~\ref{app:additional_analyses} presents additional
ablations, risk calibration results, and hyperparameter sensitivity
analyses, and Section~\ref{app:qualitative_limitations} provides
qualitative comparisons, representative failure cases, and limitations.

\section{Additional Method Details}
\label{app:method_details}

\subsection{Prediction-State Definitions and Binning}
\label{app:state_binning}

The class-conditional state in Eq.~\eqref{eq:state} characterizes
class-specific evidence, predictive ambiguity, and teacher--student
consistency. The teacher class margin is
\begin{equation}
	m_t(c,x)=
	\frac{
		p_t(c\mid x)-
		\max_{k\in\mathcal G\setminus\{c\}}p_t(k\mid x)+1
	}{2},
	\label{eq:app_teacher_margin}
\end{equation}
and the normalized predictive entropy is
\begin{equation}
	H_t(x)=
	-\frac{1}{\log C}
	\sum_{k\in\mathcal G}
	p_t(k\mid x)
	\log\bigl(p_t(k\mid x)+\epsilon\bigr),
	\label{eq:app_teacher_entropy}
\end{equation}
where $\epsilon=10^{-8}$. Teacher--student consistency is measured by
$d_{ts}(c,x)=|p_t(c\mid x)-p_s(c\mid x)|$. Thus, the teacher
probability and margin describe absolute and relative evidence for
class $c$, while entropy and disagreement characterize predictive
ambiguity and cross-model consistency, respectively.

For a state variable $v\in\{p,m,h,d\}$, let
$0=e_{v,0}<e_{v,1}<\cdots<e_{v,K_v}=1$ denote its ordered bin
boundaries. We define
\begin{equation}
	b_v(u)=
	\sum_{j=1}^{K_v-1}
	\mathbb I\!\left[u>e_{v,j}\right],
	\qquad u\in[0,1].
	\label{eq:app_binning_function}
\end{equation}

A value equal to an internal boundary is assigned to the lower adjacent
bin. Table~\ref{tab:app_binning} summarizes the binning configurations.

\begin{table}[ht]
	\centering
	{\small
	\setlength{\tabcolsep}{1mm}
	\begin{tabular}{lcc}
		\toprule
		Quantity & Bins & Internal boundaries \\
		\midrule
		$p_t(c\mid x)$ & 8 & $j/8,\ j=1,\ldots,7$ \\
		$m_t(c,x)$ & 6 & $j/6,\ j=1,\ldots,5$ \\
		$H_t(x)$ & 5 & $j/5,\ j=1,\ldots,4$ \\
		$d_{ts}(c,x)$ & 5 & $j/5,\ j=1,\ldots,4$ \\
		\bottomrule
	\end{tabular}}
	\caption{Uniform discretization of the class-conditional prediction
		state over $[0,1]$.}
	\label{tab:app_binning}
\end{table}

\subsection{Online Estimation of Action Error Statistics}
\label{app:risk_statistics}

For each class--state pair $(c,z)$, we associate a total weighted count
$N_{c,z}$, inclusion and exclusion error counts
$E_{c,z}^{\mathrm{inc}}$ and $E_{c,z}^{\mathrm{exc}}$, and
action-specific support $s_{c,z}^{a}$, where
$a\in\{\mathrm{inc},\mathrm{exc}\}$. With
$\pi_c^{(0)}=1/C$ and the prior pseudo-count $n_0=64$, these quantities
are initialized as
\begin{equation}
	\begin{aligned}
		N_{c,z}^{(0)}
		&=n_0,\\
		E_{c,z}^{\mathrm{inc},(0)}
		&=n_0\bigl(1-\pi_c^{(0)}\bigr),\\
		E_{c,z}^{\mathrm{exc},(0)}
		&=n_0\pi_c^{(0)},\\
		s_{c,z}^{a,(0)}
		&=0.
	\end{aligned}
	\label{eq:app_risk_initialization}
\end{equation}
The initialization assigns the corresponding prior action-error means
before online observations are accumulated.

At iteration $t$, the current labeled mini-batch is incorporated through
exponentially decayed updates:
\begin{align}
	N_{c,z}^{(t)}
	&=\rho_nN_{c,z}^{(t-1)}
	+\Delta N_{c,z}^{(t)},\\
	E_{c,z}^{a,(t)}
	&=\rho_nE_{c,z}^{a,(t-1)}
	+\Delta E_{c,z}^{a,(t)},\\
	s_{c,z}^{a,(t)}
	&=\rho_ns_{c,z}^{a,(t-1)}
	+\Delta s_{c,z}^{a,(t)},
	\label{eq:app_risk_update}
\end{align}
where $\rho_n=0.995$. This update allows the statistics to follow the
evolving predictions during training.

For class $c$, let $V$ denote the number of labeled voxels in the
mini-batch and $n_c$ the number belonging to class $c$. Positive and
negative voxels receive weights
$V/(2\max(n_c,1))$ and
$V/(2\max(V-n_c,1))$, respectively, with each weight capped at 16.
These weights limit domination by the more frequent group while
avoiding excessive contributions from rare samples.

Support is counted once per mini-batch sample for each action and
class--state pair, irrespective of the number of its voxels assigned to
the same bin. Let
$\pi_c^{\mathrm{inc}}=1-\pi_c^{(0)}$ and
$\pi_c^{\mathrm{exc}}=\pi_c^{(0)}$ denote the prior action-error means.
For a state with observed support, we use its empirical action-error
mean; otherwise, we use the corresponding prior mean:
\begin{equation}
	\begin{aligned}
		\mu_{c,z}^{a}
		&=
		\begin{cases}
			\dfrac{E_{c,z}^{a}}{\max(N_{c,z},1)},
			& s_{c,z}^{a}>0,\\[1mm]
			\pi_c^{a},
			& s_{c,z}^{a}=0,
		\end{cases}\\
		n_{c,z}^{\mathrm{eff},a}
		&=n_0+s_{c,z}^{a},\\
		\rho_{c,z}^{a}
		&=\frac{s_{c,z}^{a}}
		{s_{c,z}^{a}+s_{\min}^{a}},\\
		(\sigma_{c,z}^{a})^2
		&=\frac{
			\mu_{c,z}^{a}\bigl(1-\mu_{c,z}^{a}\bigr)}
		{n_{c,z}^{\mathrm{eff},a}+1}.
	\end{aligned}
	\label{eq:app_risk_estimates}
\end{equation}
Here, $\rho_{c,z}^{a}$ measures statistical support, and
$(\sigma_{c,z}^{a})^2$ is the variance proxy used for risk calibration.
We set
$s_{\min}^{\mathrm{inc}}=s_{\min}^{\mathrm{exc}}=8$.
A class--state pair without observed support therefore has zero
reliability and uses its action-specific prior mean.

For the class-conditioned residual offset, the per-class residuals in
Eq.~\eqref{eq:point_residual} are summarized by a 16-bin histogram over
$[0,1]$ using the same decay rate $\rho_n$. We use the
$\alpha_b=0.60$ quantile, constrain $\Delta_c$ to $[0,0.08]$, and retain
its previous value when the current mini-batch contains no valid
residual for class $c$.

\subsection{Normalization in Class-Balanced Posterior Matching}
\label{app:class_balanced_pm}

Equation~\eqref{eq:class_balanced_pm} is evaluated over all unlabeled
voxels in the current mini-batch. We include a class-wise matching term only when its effective mass
exceeds $\epsilon_m=10^{-6}$, thereby avoiding division by a
numerically vanishing denominator. Each normalized class-wise term is
clipped at $C_{\mathrm{bal}}=5$. If the active set is empty, the loss reduces to
the global reliability-weighted objective
\begin{equation}
	\mathcal L_{\mathrm{pm}}=
	\frac{
		\sum_{x\in\Omega_u}
		w(x)\ell_{\mathrm{pm}}(x)}
	{\max\!\left(
		\sum_{x\in\Omega_u}w(x),1\right)}.
	\label{eq:app_pm_fallback}
\end{equation}
This expression is zero when all voxel weights vanish.

The effective matching mass
$M_c^{\mathrm{pm}}=\sum_{x\in\Omega_u}q(c\mid x)w(x)$ differs from
the posterior class proportion
$m_c=|\Omega_u|^{-1}\sum_{x\in\Omega_u}q(c\mid x)$ used for class
proportion calibration. The former measures the risk-aware effective support of each class and
serves as the denominator of its class-wise matching term, whereas the
latter represents the average posterior mass assigned to that class.

\subsection{Loss Definitions}
\label{app:losses}

The supervised objective combines region-based segmentation losses with
a signed-distance-based geometric regularizer. Let
$y_c(x)=\mathbb I[Y(x)=c]$, $n_c=\sum_{x\in\Omega_l}y_c(x)$, and
$\mathcal G_l=\{c\in\mathcal G:n_c>0\}$. For $c\in\mathcal G_l$, the
unnormalized class weight is
$\widetilde\omega_c=|\Omega_l|/(|\mathcal G_l|n_c)$. The weights of
present classes are normalized to unit mean and clipped to $[1/5,5]$;
when $|\mathcal G_l|\leq1$, they are set to one.

Let $\operatorname{sg}[\cdot]$ denote stop-gradient. We assign a modest
additional weight to uncertain labeled voxels using
$h(x)=1+0.5\operatorname{sg}[H_s(x)]$, where $H_s$ is the normalized
entropy of the student prediction. The resulting cross-entropy loss is
\begin{equation}
	\mathcal L_{\mathrm{CE}}^{\mathrm{bal}}
	=
	-\frac{
		\sum_{x\in\Omega_l}h(x)
		\sum_{c\in\mathcal G}\omega_c y_c(x)
		\log p_s(c\mid x)}
	{\sum_{x\in\Omega_l}h(x)}.
	\label{eq:app_balanced_ce}
\end{equation}

The Dice loss is averaged over the foreground classes
$\mathcal G_{\mathrm{fg}}=\mathcal G\setminus\{0\}$:
{\small
\begin{equation}
	\mathcal L_{\mathrm{Dice}}
	=
	1-\frac{1}{|\mathcal G_{\mathrm{fg}}|}
	\sum_{c\in\mathcal G_{\mathrm{fg}}}
	\frac{
		2\sum_{x\in\Omega_l}p_s(c\mid x)y_c(x)+\epsilon_D}
	{
		\sum_{x\in\Omega_l}p_s(c\mid x)
		+\sum_{x\in\Omega_l}y_c(x)+\epsilon_D},
	\label{eq:app_dice}
\end{equation}}
where $\epsilon_D=10^{-6}$.

For each class $c\in\mathcal G_l$, we define the normalized truncated
signed-distance target as
\begin{equation}
	d_{Y,c}(x)
	=
	\frac{1}{\tau_d}
	\operatorname{clip}\!\left(
	\operatorname{dist}(x,\Omega\setminus\Omega_c)
	-\operatorname{dist}(x,\Omega_c),
	-\tau_d,\tau_d
	\right),
	\label{eq:app_sdf_target}
\end{equation}
where $\Omega_c=\{x:Y(x)=c\}$ and $\tau_d=20$. Classes absent from the
labeled mini-batch are excluded from the geometric losses. The labeled
distance-field loss is
\begin{equation}
	\mathcal L_{\mathrm{sdf}}^l
	=
	\frac{1}{|\mathcal G_l||\Omega_l|}
	\sum_{c\in\mathcal G_l}\sum_{x\in\Omega_l}
	\operatorname{smooth}_{L_1}
	\left(\hat d_{\theta,c}(x)-d_{Y,c}(x)\right).
	\label{eq:app_sdf_loss}
\end{equation}

An unnormalized signed distance field satisfies
$\|\nabla s\|_2=1$ almost everywhere. Since the normalized target is
$d=s/\tau_d$ within the unclipped region, its corresponding gradient
magnitude is $\|\nabla d\|_2=\tau_d^{-1}$. We impose this condition only
within a narrow band around the object boundary. Let
$\mathcal G_{l,\mathrm{fg}}=\mathcal G_l\setminus\{0\}$ and
\begin{equation}
	g_{\theta,c}(x)
	=
	\sqrt{
		\|\nabla^+\hat d_{\theta,c}(x)\|_2^2+\epsilon_g},
	\qquad \epsilon_g=10^{-8},
\end{equation}
where $\nabla^+$ denotes forward finite differences along the three
spatial axes. The labeled Eikonal regularizer is
\begin{equation}
	\mathcal L_{\mathrm{eik}}^l
	=
	\frac{
		\displaystyle
		\sum_{c\in\mathcal G_{l,\mathrm{fg}}}
		\sum_{x\in\Omega_l}
		\mathbb I[|d_{Y,c}(x)|\leq\delta_{\mathrm{eik}}]
		\left(g_{\theta,c}(x)-\tau_d^{-1}\right)^2}
	{
		\displaystyle
		\max\!\left(
		\sum_{c\in\mathcal G_{l,\mathrm{fg}}}
		\sum_{x\in\Omega_l}
		\mathbb I[|d_{Y,c}(x)|\leq\delta_{\mathrm{eik}}],1
		\right)},
	\label{eq:app_eikonal}
\end{equation}
where $\delta_{\mathrm{eik}}=0.25$ is the normalized boundary-band
width. With $\tau_d=20$, this corresponds to a distance of five voxels.

The supervised loss is
\begin{equation}
	\mathcal L_{\mathrm{sup}}
	=
	\mathcal L_{\mathrm{CE}}^{\mathrm{bal}}
	+\mathcal L_{\mathrm{Dice}}
	+\lambda_{\mathrm{sdf}}^l\mathcal L_{\mathrm{sdf}}^l
	+\lambda_{\mathrm{eik}}^l\mathcal L_{\mathrm{eik}}^l.
\end{equation}

All stages of the cumulative component analysis, including Sup. Only use the supervised signed distance field and Eikonal losses with weights $\lambda_{\mathrm{sdf}}^l=0.20$ and $\lambda_{\mathrm{eik}}^l=0.05$, respectively. The geometry loss ablation removes both terms. 

\subsection{Training Procedure}
\label{app:training_procedure}

Let $e(t)$ denote the epoch containing iteration $t$. The unlabeled
branch is activated at $e_{\mathrm{ssl}}=24$; before this epoch,
$\lambda_u(t)=0$ and no unlabeled mini-batch is sampled. After
activation, the ramp-up factor $r(t)$ increases over 50 epochs.
Algorithm~\ref{alg:rbapm} summarizes the complete training procedure.

\renewcommand{\algorithmicrequire}{\textbf{Input:}}
\renewcommand{\algorithmicensure}{\textbf{Output:}}

\begin{algorithm}[ht]
	\caption{Training Procedure for \textsc{RBAPM}}
	\label{alg:rbapm}
	\begin{algorithmic}[1]
		\REQUIRE Labeled set $\mathcal D_l$, unlabeled set
		$\mathcal D_u$, student $f_\theta$, and iterations $T$
		\ENSURE Trained student parameters $\theta$
		
		\STATE Set $\bar\theta\leftarrow\theta$; compute
		$\{\pi_c\}_{c\in\mathcal G}$; initialize the action error
		statistics, $\Delta_c^{(0)}\leftarrow0$, and
		$\eta_c^{(0)}\leftarrow0$
		
		\FOR{$t=1,\ldots,T$}
		\STATE Sample $\mathcal B_l\subset\mathcal D_l$
		
		\STATE Compute student and teacher predictions on
		$\mathcal B_l$ and evaluate
		$\mathcal L_{\mathrm{sup}}$ using
		Eq.~\eqref{eq:supervised_loss}
		
		\STATE Update the action error statistics and
		class-conditioned residual offsets from $\mathcal B_l$
		
		\STATE Infer the labeled action-aware class posterior
		$q_l^{(t)}$ and compute $a_{\mathrm{fg}}(t)$ using
		Eq.~\eqref{eq:foreground_action_posterior_error}
		
		\IF{$e(t)\geq e_{\mathrm{ssl}}$}
		\STATE Compute $\widetilde Q(t)$ and
		$\lambda_u(t)$ using
		Eq.~\eqref{eq:unlabeled_weight}
		
		\STATE Sample $\mathcal B_u\subset\mathcal D_u$ and
		compute its student and teacher predictions
		
		\STATE Using $\eta^{(t-1)}$, infer
		$q_u^{(t)}$ under the risk-budget constraint using
		Eqs.~\eqref{eq:budget}
		and~\eqref{eq:posterior_solution}
		
		\STATE Compute $w^{(t)}(x)$ using
		Eq.~\eqref{eq:voxel_weight} and evaluate
		$\mathcal L_u$ by class-balanced posterior matching;
		hold $q_u^{(t)}$ and $w^{(t)}$ fixed when optimizing
		the student
		
		\STATE Estimate $m_c^{(t)}$ from $q_u^{(t)}$ and
		update $\eta_c^{(t)}$ for
		$c\in\mathcal G\setminus\{0\}$ using
		Eq.~\eqref{eq:eta_update}; set
		$\eta_0^{(t)}=0$
		\ELSE
		\STATE Set $\lambda_u(t)=0$, $\mathcal L_u=0$, and
		$\eta^{(t)}=\eta^{(t-1)}$
		\ENDIF
		
		\STATE Update $\theta$ using
		Eq.~\eqref{eq:overall_objective}
		
		\STATE Update the teacher as
		$\bar\theta\leftarrow
		\mu_{e(t)}\bar\theta+
		(1-\mu_{e(t)})\theta$
		\ENDFOR
		
		\RETURN $\theta$
	\end{algorithmic}
\end{algorithm}

\section{Datasets and Experimental Settings}
\label{app:experimental_protocol}

\subsection{Motivation for Dataset Selection}
\label{app:dataset_motivation}

The evaluation comprises three public benchmarks and one in-house
epicardial adipose tissue (EAT) dataset. They span MR and CT imaging,
single- and multi-class segmentation, and targets with different
foreground prevalences and geometries. BraTS2019 and MSD Brain Tumour
provide two related multi-class brain tumor settings, whereas MSD Heart
provides a single-structure cardiac task. The in-house EAT cohort adds a
multi-center clinical cardiac CT setting with a thin and spatially sparse
foreground.

Public and controlled-access EAT resources are available
\citep{siriapisith2021eat,prinzi2025multid4cad}, but differ from the
present cohort in acquisition setting, study population, and reference
annotation procedure. The present dataset comprises a three-center
cohort of subjects with and without atrial fibrillation, with EAT masks
manually delineated and independently reviewed by experienced
clinicians.

\subsection{Dataset Descriptions and Data Splits}
\label{app:datasets}

\paragraph{BraTS2019.}
We use the 335 cases with publicly available reference annotations from
the BraTS2019 training release~\citep{menze2015brats}. Each case contains
four co-registered MR sequences: native T1-weighted, post-contrast
T1-weighted, T2-weighted, and T2-FLAIR images. The annotations distinguish
necrotic and non-enhancing tumor core (NCR/NET), peritumoral edema (ED),
and enhancing tumor (ET). The cases are divided at the patient level into
268 training, 34 validation, and 33 testing cases. Within the training
partition, 27 and 54 cases are treated as labeled data in the nominal
10\% and 20\% settings, respectively.

\paragraph{MSD Brain Tumour.}
We use the 484 cases with publicly available reference annotations from
the MSD Brain Tumour task~\citep{antonelli2022msd}. Each case contains
T1-weighted, post-contrast T1-weighted, T2-weighted, and T2-FLAIR MR
sequences, with annotations for edema, enhancing tumor, and
non-enhancing tumor. We use 388 cases for training, 48 for validation,
and 48 for testing; the nominal 10\% and 20\% settings contain 39 and
78 labeled training cases, respectively. 

\paragraph{MSD Heart.}
We use the 20 cases with publicly available reference annotations from
the MSD Heart task~\citep{antonelli2022msd}. The dataset contains
single-phase three-dimensional cardiac MR images, with the left atrium
as the segmentation target. We use five-fold cross-validation at the
patient level. Each fold contains 14 training, two validation, and four
test cases. Of the 14 training cases, two are labeled and 12 are
unlabeled in the nominal 10\% setting; three are labeled and 11 are
unlabeled in the nominal 20\% setting. We average the results over five
random seeds within each fold and report the mean and standard deviation
of the five fold means.

\paragraph{In-house EAT dataset.}
The experiments use 83 cardiac CT volumes acquired at three clinical
centers from subjects with atrial fibrillation and control subjects.
Institutional identities are withheld during anonymous review. EAT reference annotations were manually delineated by four cardiac
surgeons, with disagreements resolved by consensus. The data are divided at the patient level into 67 training,
eight validation, and eight testing cases, with no subject overlap. The
nominal 10\% and 20\% settings contain seven and 13 labeled training
cases, respectively.

The study was approved by ethics committee; identifying details
	and approval number withheld during anonymous review, and informed consent was
	waived because of the retrospective study design. The data are planned for release
	after publication.

\begin{table}[t]
	\centering
	{\small
	\setlength{\tabcolsep}{1mm}
	\begin{tabular}{@{}lrrrrrr@{}}
		\toprule
		Dataset & $N$ &
		\multicolumn{3}{c}{Split} &
		\multicolumn{2}{c}{Labeled} \\
		\cmidrule(lr){3-5}\cmidrule(lr){6-7}
		& & Train & Val. & Test & 10\% & 20\% \\
		\midrule
		BraTS2019    & 335 & 268 & 34 & 33 & 27 & 54 \\
		MSD Brain    & 484 & 388 & 48 & 48 & 39 & 78 \\
		MSD Heart & 20 & 14 & 2 & 4 & 2 & 3 \\
		In-house EAT & 83  & 67  & 8  & 8  & 7  & 13 \\
		\bottomrule
	\end{tabular}}
	\caption{Dataset sizes and patient-level partitions. $N$ denotes the
		total number of cases. For MSD Heart, the split and labeled counts are
		given per fold. The last two columns report the numbers of labeled
		training cases in the nominal 10\% and 20\% settings.}
	\label{tab:app_datasets}
\end{table}

\subsection{Preprocessing and Data Augmentation}
\label{app:preprocessing}

All models were trained using $96^3$ patches. Each training patch and
each complete validation or test volume was independently standardized
per modality using the mean and standard deviation of its nonzero
voxels.

For unlabeled data, the teacher and student received the same spatial
view. The teacher received no additional intensity perturbation, whereas
the student input was $x_s=s\odot x_w+\epsilon$, where
$s\sim\mathcal N(1,0.1^2)$ was sampled independently for each channel
and $\epsilon\sim\mathcal N(0,0.1^2)$ was sampled voxel-wise. Both
perturbations were applied after intensity normalization.

\subsection{Evaluation Metrics}
\label{app:metrics}

For a predicted foreground set $P$ and ground-truth set $Y$, Dice is
\begin{equation}
    \operatorname{Dice}(P,Y)=
    \frac{2|P\cap Y|}{|P|+|Y|}.
    \label{eq:app_dice_metric}
\end{equation}
HD95 is the 95th percentile of the bidirectional surface distances
between $P$ and $Y$, reported in voxels. Dice is set to one when both
masks are empty. HD95 is set to zero when both masks are empty and to
infinity when exactly one mask is empty; non-finite HD95 values are
excluded from finite aggregate means.

For each evaluation region, the omission and false-inclusion rates are
computed from true positives (TP), false negatives (FN), and false
positives (FP):
\begin{equation}
    \operatorname{Om}=\frac{\mathrm{FN}}{\mathrm{TP}+\mathrm{FN}},
    \qquad
    \operatorname{FI}=\frac{\mathrm{FP}}{\mathrm{TP}+\mathrm{FP}}.
    \label{eq:app_error_metrics}
\end{equation}

For BraTS2019 and MSD Brain Tumour, Dice and HD95 are averaged over
WT, TC, and ET within each case and then across cases. In the BraTS2019
component analyses, omission and false-inclusion rates are computed
separately for WT, TC, and ET and reported as the unweighted mean over
the three regions. For MSD Heart, standard deviations are reported across folds;
for the other datasets, it is reported across runs.

\section{Additional Quantitative Results}
\label{app:quantitative_results}

\subsection{Results on MSD Brain Tumour and In-House EAT}
\label{app:additional_dataset_results}

\paragraph{In-house EAT.}
\begin{table}[t]
	\centering
	{\small
	\setlength{\tabcolsep}{1mm}
	\begin{tabular}{@{}lccc@{}}
		\toprule
		Method & Labeled & Dice$\uparrow$ & HD95$\downarrow$ \\
		\midrule
		
		Sup. Only & 10\%
		& $34.64_{4.25}$ & $281.19_{6.55}$ \\
		
		DyCON & 10\%
		& $45.27_{4.87}$ & $225.84_{17.82}$ \\
		
		MetaSSL & 10\%
		& $47.73_{3.89}$ & $211.37_{14.31}$ \\
		
		DuCiSC & 10\%
		& $48.94_{4.57}$ & $220.96_{20.44}$ \\
		
		BCSI & 10\%
		& $\underline{50.86}_{4.32}$
		& $\underline{188.73}_{12.66}$ \\
		
		RBAPM & 10\%
		& $\mathbf{53.87}_{4.01}$
		& $\mathbf{175.96}_{10.54}$ \\
		
		\midrule
		
		Sup. Only & 20\%
		& $40.82_{5.05}$ & $254.36_{11.93}$ \\
		
		DyCON & 20\%
		& $50.65_{4.32}$ & $202.18_{14.92}$ \\
		
		MetaSSL & 20\%
		& $53.22_{4.78}$ & $194.72_{16.55}$ \\
		
		DuCiSC & 20\%
		& $52.37_{3.58}$ & $197.84_{12.08}$ \\
		
		BCSI & 20\%
		& $\underline{55.15}_{4.49}$
		& $\mathbf{172.46}_{18.37}$ \\
		
		RBAPM & 20\%
		& $\mathbf{57.58}_{3.87}$
		& $\underline{179.66}_{9.41}$ \\
		
		\midrule
		
		Full Sup. & 100\%
		& $62.44_{3.17}$ & $159.38_{13.52}$ \\
		
		\bottomrule
	\end{tabular}}
	\caption{Results on the in-house EAT dataset. Dice is reported in
		percent and HD95 in voxels. Standard deviations over five runs are
		shown as subscripts. Bold and underlined values indicate the best
		and second-best semi-supervised results, respectively. Full Sup. is
		excluded from ranking.}
	\label{tab:app_eat_results}
\end{table}

RBAPM achieves the highest Dice at both label ratios and the lowest HD95
under the 10\% setting. At 20\%, BCSI obtains the lowest mean HD95,
whereas RBAPM retains the highest Dice and shows lower observed
run-to-run variation in boundary accuracy. The results indicate
consistent improvements in segmenting the thin and spatially sparse EAT
region, although a gap to full supervision remains.

\paragraph{MSD Brain Tumour.}
Table~\ref{tab:app_msd_brain_results} reports region-wise results under
the 10\% and 20\% labeled-data settings. RBAPM achieves the highest mean
Dice and the lowest mean HD95 at both ratios. Its improvements extend
across WT, TC, and ET, with particularly favorable results for the
smaller TC and ET regions. ET remains the most variable and
boundary-sensitive region across methods.

\begin{table*}[t]
	\centering
	{\small
	\setlength{\tabcolsep}{1mm}
	\begin{tabular}{@{}llcccccccc@{}}
		\toprule
		Method & Labeled &
		\multicolumn{2}{c}{WT} &
		\multicolumn{2}{c}{TC} &
		\multicolumn{2}{c}{ET} &
		\multicolumn{2}{c}{Mean} \\
		\cmidrule(lr){3-4}
		\cmidrule(lr){5-6}
		\cmidrule(lr){7-8}
		\cmidrule(lr){9-10}
		& &
		Dice$\uparrow$ & HD95$\downarrow$ &
		Dice$\uparrow$ & HD95$\downarrow$ &
		Dice$\uparrow$ & HD95$\downarrow$ &
		Dice$\uparrow$ & HD95$\downarrow$ \\
		\midrule
		
		Sup. Only & 10\%
		& $80.46_{4.21}$ & $27.64_{7.35}$
		& $74.50_{5.06}$ & $20.83_{5.28}$
		& $65.25_{6.18}$ & $46.25_{15.46}$
		& $73.40_{3.76}$ & $31.57_{8.60}$ \\
		
		DyCON & 10\%
		& $83.72_{3.08}$ & $22.45_{6.74}$
		& $78.10_{3.91}$ & $16.72_{4.36}$
		& $70.05_{5.33}$ & $34.88_{11.09}$
		& $77.29_{3.11}$ & $24.68_{4.38}$ \\
		
		MetaSSL & 10\%
		& $84.58_{3.36}$ & $20.28_{5.59}$
		& $78.46_{2.71}$ & $15.46_{4.92}$
		& $69.32_{4.72}$ & $31.72_{9.84}$
		& $77.45_{3.32}$ & $22.49_{5.86}$ \\
		
		DuCiSC & 10\%
		& $83.96_{2.37}$ & $23.11_{7.23}$
		& $\underline{79.12}_{4.18}$ & $\underline{13.98}_{3.89}$
		& $\underline{70.54}_{4.56}$ & $\underline{29.86}_{8.53}$
		& $\underline{77.87}_{2.62}$ & $22.32_{4.98}$ \\
		
		BCSI & 10\%
		& $\underline{85.23}_{3.67}$ & $\mathbf{14.76}_{4.31}$
		& $77.85_{3.61}$ & $16.21_{5.73}$
		& $69.61_{5.81}$ & $33.54_{12.57}$
		& $77.56_{3.34}$ & $\underline{21.50}_{6.59}$ \\
		
		RBAPM & 10\%
		& $\mathbf{85.94}_{2.59}$ & $\underline{15.32}_{4.68}$
		& $\mathbf{81.72}_{2.94}$ & $\mathbf{9.84}_{3.24}$
		& $\mathbf{72.36}_{4.13}$ & $\mathbf{23.16}_{8.76}$
		& $\mathbf{80.01}_{2.77}$ & $\mathbf{16.11}_{4.48}$ \\
		
		\midrule
		
		Sup. Only & 20\%
		& $82.31_{3.14}$ & $23.84_{6.19}$
		& $75.02_{4.36}$ & $18.31_{4.71}$
		& $68.42_{5.47}$ & $39.62_{12.15}$
		& $75.25_{3.84}$ & $27.26_{5.19}$ \\
		
		DyCON & 20\%
		& $85.11_{2.74}$ & $19.16_{5.14}$
		& $\underline{78.45}_{3.16}$ & $14.89_{4.06}$
		& $70.31_{4.42}$ & $31.24_{9.73}$
		& $77.96_{3.07}$ & $21.76_{3.72}$ \\
		
		MetaSSL & 20\%
		& $85.76_{2.91}$ & $17.52_{4.83}$
		& $78.02_{3.79}$ & $14.37_{4.52}$
		& $70.52_{3.52}$ & $29.18_{8.31}$
		& $78.10_{2.79}$ & $20.36_{4.56}$ \\
		
		DuCiSC & 20\%
		& $84.91_{2.46}$ & $20.44_{5.91}$
		& $78.33_{2.42}$ & $\underline{12.63}_{3.57}$
		& $\underline{72.38}_{4.91}$ & $\underline{25.72}_{7.28}$
		& $\underline{78.54}_{2.66}$ & $\underline{19.60}_{4.60}$ \\
		
		BCSI & 20\%
		& $\underline{86.54}_{3.02}$ & $\underline{13.88}_{3.64}$
		& $78.34_{3.51}$ & $14.95_{5.12}$
		& $69.42_{5.17}$ & $30.65_{10.52}$
		& $78.10_{3.18}$ & $19.83_{5.69}$ \\
		
		RBAPM & 20\%
		& $\mathbf{87.06}_{1.96}$ & $\mathbf{12.58}_{3.87}$
		& $\mathbf{82.08}_{2.68}$ & $\mathbf{9.62}_{3.06}$
		& $\mathbf{73.16}_{3.74}$ & $\mathbf{24.03}_{7.31}$
		& $\mathbf{80.77}_{2.66}$ & $\mathbf{15.41}_{3.94}$ \\
		
		\midrule
		
		Full Sup. & 100\%
		& $88.12_{1.52}$ & $10.72_{3.61}$
		& $83.41_{2.37}$ & $8.86_{3.28}$
		& $75.88_{3.46}$ & $18.94_{8.17}$
		& $82.47_{1.97}$ & $12.84_{4.49}$ \\
		
		\bottomrule
	\end{tabular}}
	\caption{Region-wise results on MSD Brain Tumour. WT, TC, and ET
		denote whole tumor, tumor core, and enhancing tumor, respectively;
		Mean is their average. Dice is reported in percent and HD95 in
		voxels. Standard deviations over five runs are shown as subscripts.
		Bold and underlined values indicate the best and second-best
		semi-supervised results, respectively. Full Sup. is excluded from
		ranking.}
	\label{tab:app_msd_brain_results}
\end{table*}

\subsection{Region-Wise Results on BraTS2019}
\label{app:brats_classwise}

\begin{table*}[ht]
	\centering
	{\small
	\setlength{\tabcolsep}{1mm}
	\begin{tabular}{@{}llcccccccc@{}}
		\toprule
		Method & Labeled &
		\multicolumn{2}{c}{WT} &
		\multicolumn{2}{c}{TC} &
		\multicolumn{2}{c}{ET} &
		\multicolumn{2}{c}{Mean} \\
		\cmidrule(lr){3-4}
		\cmidrule(lr){5-6}
		\cmidrule(lr){7-8}
		\cmidrule(lr){9-10}
		& &
		Dice$\uparrow$ & HD95$\downarrow$ &
		Dice$\uparrow$ & HD95$\downarrow$ &
		Dice$\uparrow$ & HD95$\downarrow$ &
		Dice$\uparrow$ & HD95$\downarrow$ \\
		\midrule
		
		Sup. Only & 10\%
		& $82.54_{3.64}$ & $22.42_{6.64}$
		& $72.62_{5.25}$ & $21.86_{5.76}$
		& $64.03_{6.87}$ & $55.79_{16.07}$
		& $73.06_{4.89}$ & $33.36_{6.99}$ \\
		
		DyCON & 10\%
		& $\mathbf{86.28}_{2.42}$ & $18.72_{3.68}$
		& $76.53_{3.80}$ & $19.49_{1.79}$
		& $\underline{67.89}_{4.91}$ & $46.07_{28.79}$
		& $\underline{76.90}_{2.18}$ & $28.09_{10.70}$ \\
		
		MetaSSL & 10\%
		& $85.87_{3.03}$ & $20.24_{4.66}$
		& $76.56_{3.94}$ & $20.56_{5.98}$
		& $65.09_{5.89}$ & $54.31_{25.14}$
		& $75.84_{3.83}$ & $31.70_{10.28}$ \\
		
		DuCiSC & 10\%
		& $85.44_{2.72}$ & $18.54_{3.88}$
		& $\underline{77.18}_{4.00}$ & $17.68_{4.48}$
		& $66.10_{4.99}$ & $59.86_{19.48}$
		& $76.24_{2.82}$ & $32.02_{8.38}$ \\
		
		BCSI & 10\%
		& $85.96_{2.57}$ & $\underline{15.72}_{3.41}$
		& $75.30_{3.80}$ & $\underline{17.63}_{3.53}$
		& $66.15_{5.46}$ & $\underline{44.72}_{21.19}$
		& $75.80_{2.92}$ & $\underline{26.02}_{8.64}$ \\
		
		RBAPM & 10\%
		& $\underline{86.20}_{2.36}$ & $\mathbf{9.01}_{3.19}$
		& $\mathbf{81.23}_{3.15}$ & $\mathbf{9.10}_{3.46}$
		& $\mathbf{71.08}_{4.62}$ & $\mathbf{28.52}_{20.70}$
		& $\mathbf{79.50}_{1.92}$ & $\mathbf{15.54}_{7.86}$ \\
		
		\midrule
		
		Sup. Only & 20\%
		& $83.98_{2.86}$ & $16.30_{3.81}$
		& $75.21_{4.10}$ & $19.58_{3.39}$
		& $68.86_{6.00}$ & $48.38_{14.84}$
		& $76.02_{4.01}$ & $28.09_{4.99}$ \\
		
		DyCON & 20\%
		& $\mathbf{87.78}_{2.22}$ & $16.77_{5.15}$
		& $\underline{78.83}_{2.98}$ & $17.63_{4.27}$
		& $70.44_{3.82}$ & $39.31_{10.94}$
		& $79.02_{2.26}$ & $24.57_{4.31}$ \\
		
		MetaSSL & 20\%
		& $86.16_{2.32}$ & $\underline{10.24}_{3.36}$
		& $78.14_{3.23}$ & $\underline{14.84}_{4.36}$
		& $70.75_{4.69}$ & $36.72_{13.65}$
		& $78.35_{2.76}$ & $\underline{20.60}_{4.84}$ \\
		
		DuCiSC & 20\%
		& $87.15_{2.17}$ & $15.89_{4.61}$
		& $78.44_{3.08}$ & $16.30_{4.13}$
		& $\underline{72.60}_{4.55}$ & $\underline{31.61}_{7.16}$
		& $\underline{79.40}_{2.22}$ & $21.27_{3.01}$ \\
		
		BCSI & 20\%
		& $86.67_{2.36}$ & $17.11_{3.96}$
		& $78.54_{3.13}$ & $20.31_{4.94}$
		& $69.53_{3.92}$ & $41.50_{20.43}$
		& $78.25_{2.16}$ & $26.30_{7.14}$ \\
		
		RBAPM & 20\%
		& $\underline{87.70}_{1.83}$ & $\mathbf{8.13}_{1.78}$
		& $\mathbf{82.27}_{2.73}$ & $\mathbf{7.96}_{1.82}$
		& $\mathbf{73.37}_{3.61}$ & $\mathbf{22.55}_{10.38}$
		& $\mathbf{81.11}_{1.84}$ & $\mathbf{12.88}_{4.04}$ \\
		
		\midrule
		
		Full Sup. & 100\%
		& $88.50_{1.32}$ & $12.67_{4.71}$
		& $80.83_{1.84}$ & $12.98_{3.18}$
		& $73.03_{2.77}$ & $43.03_{18.17}$
		& $80.79_{0.98}$ & $22.89_{7.50}$ \\
		
		\bottomrule
	\end{tabular}}
	\caption{Region-wise results on BraTS2019. WT, TC, and ET denote
		whole tumor, tumor core, and enhancing tumor, respectively; Mean is
		their average. Dice is reported in percent and HD95 in voxels. Each
		entry gives the mean with the standard deviation as a subscript over
		five runs. Bold and underlined values indicate the best and
		second-best semi-supervised results, respectively. The fully
		supervised reference is excluded from ranking.}
	\label{tab:app_brats_classwise}
\end{table*}

Table~\ref{tab:app_brats_classwise} reports Dice and HD95 for WT, TC,
ET, and their mean under the 10\% and 20\% labeled-data settings. RBAPM
achieves the lowest HD95 for all three regions and the highest Dice for
TC and ET, while remaining close to the best WT result. This pattern
shows that the overall improvement extends to the smaller tumor regions.

On BraTS2019 with 20\% labeled data, RBAPM achieves a slightly higher ET Dice than the fully supervised V-Net. RBAPM can increase supervision for foreground voxels omitted by the teacher, and class-balanced posterior matching preserves the contribution of small foreground classes during training. The fully supervised reference retains better mean Dice and HD95 on MSD Brain Tumour, MSD Heart, and EAT.

\FloatBarrier

\paragraph{Results with three or five labeled cases.}
We further compare RBAPM with SemiSAM+~\citep{zhang2025semisam} and SFR~\citep{10847777} on BraTS2019 using three or five labeled training cases (Table~\ref{tab:few_labels}). With three labeled cases, RBAPM achieves the highest mean Dice, while SemiSAM+ obtains the lowest mean HD95. With five labeled cases, SFR performs best on both metrics.

\begin{table}[t]
	\centering
	{\small
		\setlength{\tabcolsep}{1mm}
		\begin{tabular}{@{}lcccc@{}}
			\toprule
			& \multicolumn{2}{c}{3 labeled cases}
			& \multicolumn{2}{c}{5 labeled cases} \\
			\cmidrule(lr){2-3}\cmidrule(lr){4-5}
			Method & Dice$\uparrow$ & HD95$\downarrow$
			& Dice$\uparrow$ & HD95$\downarrow$ \\
			\midrule
			Sup. Only & 47.80 & 38.52 & 53.66 & 37.00 \\
			SemiSAM+  & 61.43 & \textbf{30.38} & 65.44 & 30.12 \\
			SFR       & 56.39 & 34.63 & \textbf{69.90} & \textbf{26.34} \\
			RBAPM     & \textbf{62.36} & 31.45 & 66.17 & 27.30 \\
			\bottomrule
	\end{tabular}}
	\caption{BraTS2019 results with three or five labeled training cases.}
	\label{tab:few_labels}
\end{table}

\section{Additional Ablation and Sensitivity Analyses}
\label{app:additional_analyses}

\subsection{Action Risk Calibration and Additional Ablations}

\paragraph{Accuracy of the action risk estimates.}
We evaluated the action risks on BraTS2019 cases excluded from both training and risk updates, using the 20\% labeled setting. Within each foreground class, we averaged the absolute gap between estimated risk and observed error across bins using the sampling weights of the voxels in each bin. We then averaged over foreground classes. After calibration, the gap decreased from 1.57 to 0.62 percentage points for inclusion and from 1.57 to 0.74 for exclusion.

\begin{table}[t]
	\centering
	{\small
		\setlength{\tabcolsep}{1mm}
		\begin{tabular}{@{}lcc@{}}
			\toprule
			Configuration & Dice$\uparrow$ & HD95$\downarrow$ \\
			\midrule
			Full RBAPM            & $\mathbf{81.11}_{1.84}$ & $\mathbf{12.88}_{4.04}$ \\
			w/o upper confidence bound & $80.38_{1.93}$ & $14.35_{4.86}$ \\
			w/o disagreement correction & $80.72_{1.93}$ & $13.39_{4.31}$ \\
			w/o teacher signal in Eq.~\eqref{eq:omission_estimate}
			& $80.70_{2.87}$ & $13.03_{4.36}$ \\
			Fixed inclusion-cost penalty & $80.46_{2.41}$ & $15.15_{2.99}$ \\
			w/o geometry losses   & $80.43_{1.84}$ & $18.52_{4.63}$ \\
			\bottomrule
	\end{tabular}}
	\caption{Additional ablations on BraTS2019 with 20\% labeled data.
		Subscripts denote standard deviations over five runs. Dice is in
		percent and HD95 in voxels.}
	\label{tab:app_additional_ablations}
\end{table}

\paragraph{Effect of class proportion calibration.}
We compared full RBAPM with the variant without class proportion calibration using paired differences across five runs. The 95\% paired $t$ intervals for the mean differences were $[-2.03,2.33]$ percentage points for Dice and $[-5.85,4.51]$ voxels for HD95. For ET, the corresponding intervals were $[-3.63,5.25]$ and $[-10.33,9.33]$. The observed ET results favor class proportion calibration, although the intervals also include zero.

\subsection{Hyperparameter Sensitivity}
\label{app:sensitivity}

\begin{figure}[t]
	\centering
	\includegraphics[width=\columnwidth]
	{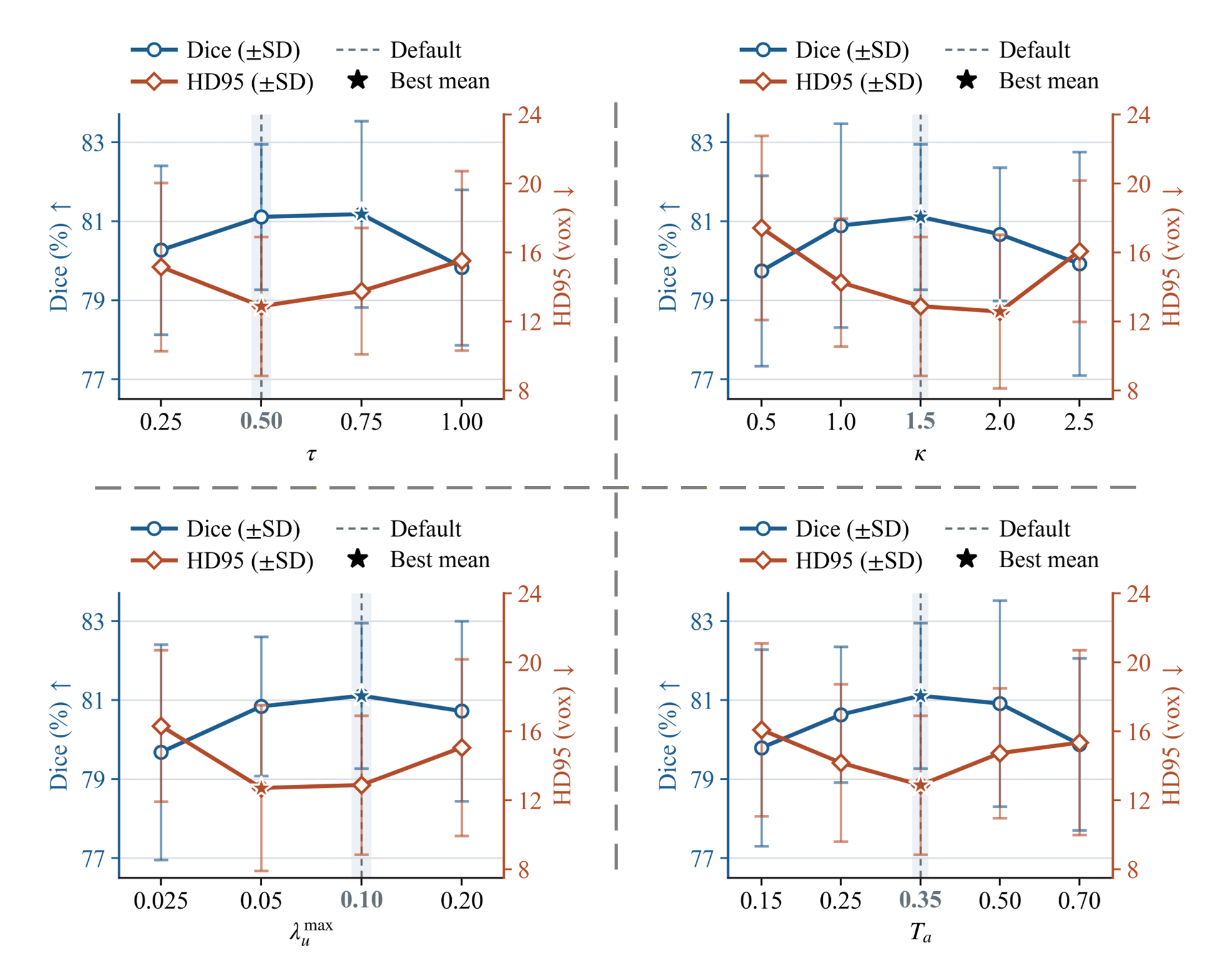}
	\caption{Hyperparameter sensitivity on BraTS2019 with 20\% labeled
		data. Curves show the mean Dice and HD95 over five runs, with error
		bars denoting standard deviations. Vertical dashed lines mark the
		default settings. Stars indicate the best observed means and do not
		denote statistical significance.}
	\label{fig:hyperparameter_sensitivity}
\end{figure}

We vary $\kappa$, $\tau$, $\lambda_u^{\max}$, and $T_a$ individually
while keeping the remaining settings fixed. As shown in
Figure~\ref{fig:hyperparameter_sensitivity}, Dice and HD95 remain
relatively stable around the default settings and deteriorate mainly
toward the tested extremes. The selected defaults provide a favorable
balance between Dice and HD95, although neighboring settings occasionally
yield a slightly better mean for one metric.

\FloatBarrier

\section{Additional Qualitative Results and Limitations}
\label{app:qualitative_limitations}

\subsection{Qualitative Results}

\begin{figure*}[t]
	\centering
	\includegraphics[width=\textwidth]
	{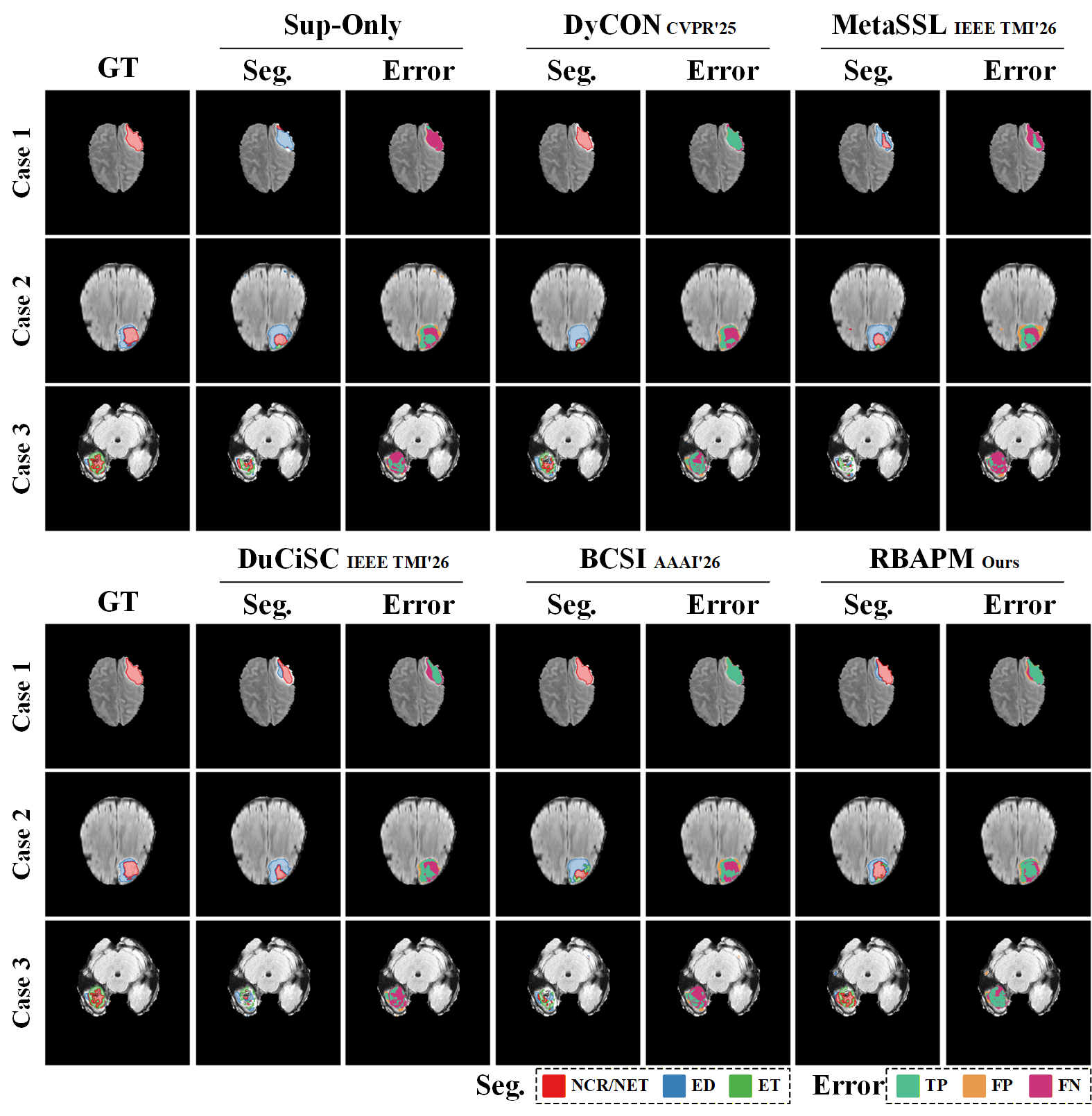}
	\caption{Qualitative comparison of all evaluated methods on
		BraTS2019 with 10\% labeled data. Seg. shows the predicted
		NCR/NET, ED, and ET regions. Error maps indicate true-positive
		(TP), false-positive (FP), and false-negative (FN) voxels.}
	\label{fig:app_brats19_qual}
\end{figure*}

\begin{figure*}[t]
	\centering
	\includegraphics[width=\textwidth]
	{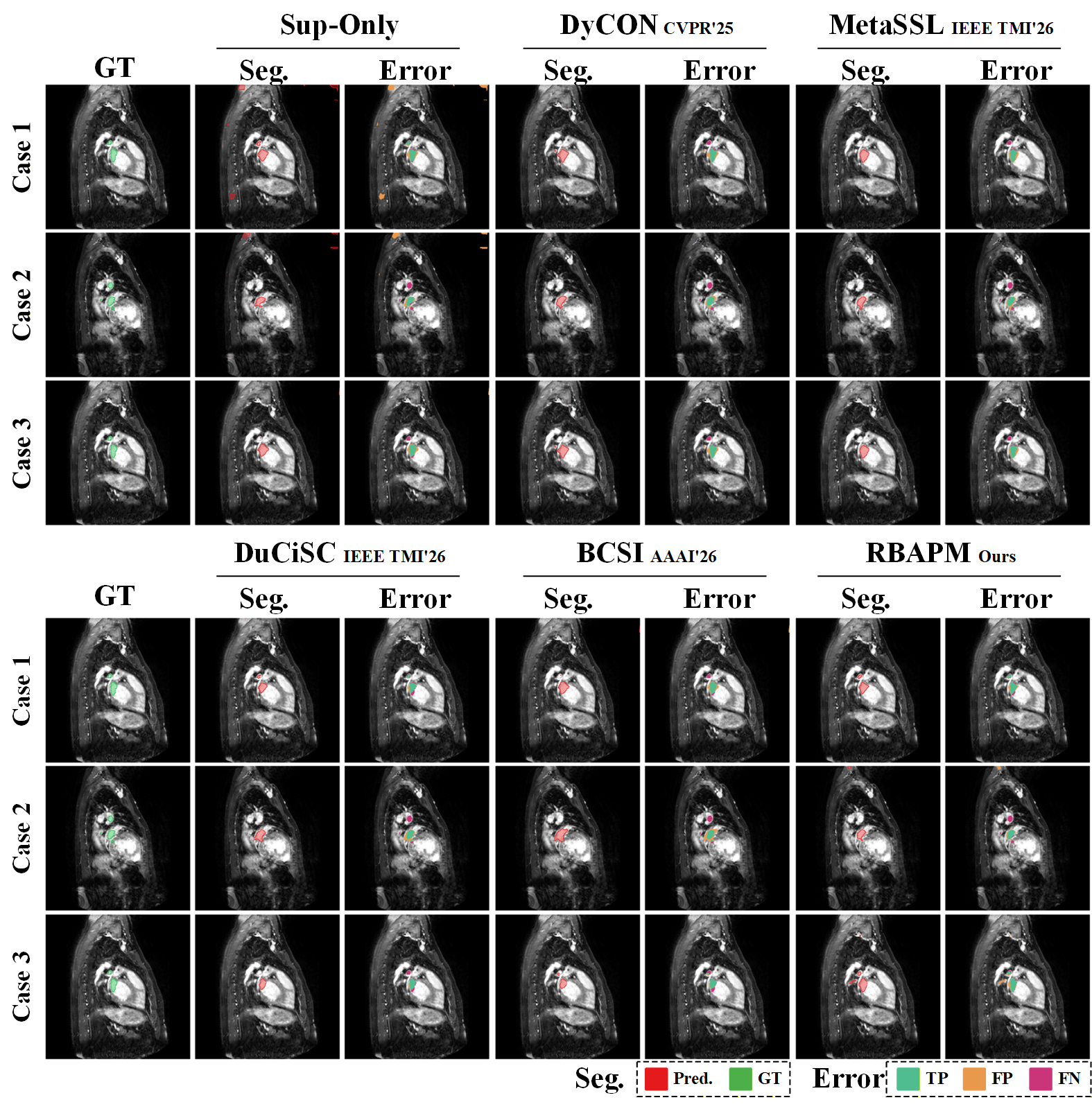}
	\caption{Qualitative comparison of all evaluated methods on
		MSD Heart with 10\% labeled data. Seg. overlays the
		prediction (Pred.) and ground truth (GT); error maps show TP, FP,
		and FN voxels.}
	\label{fig:app_heart_qual}
\end{figure*}

\begin{figure*}[t]
	\centering
	\includegraphics[width=\textwidth]
	{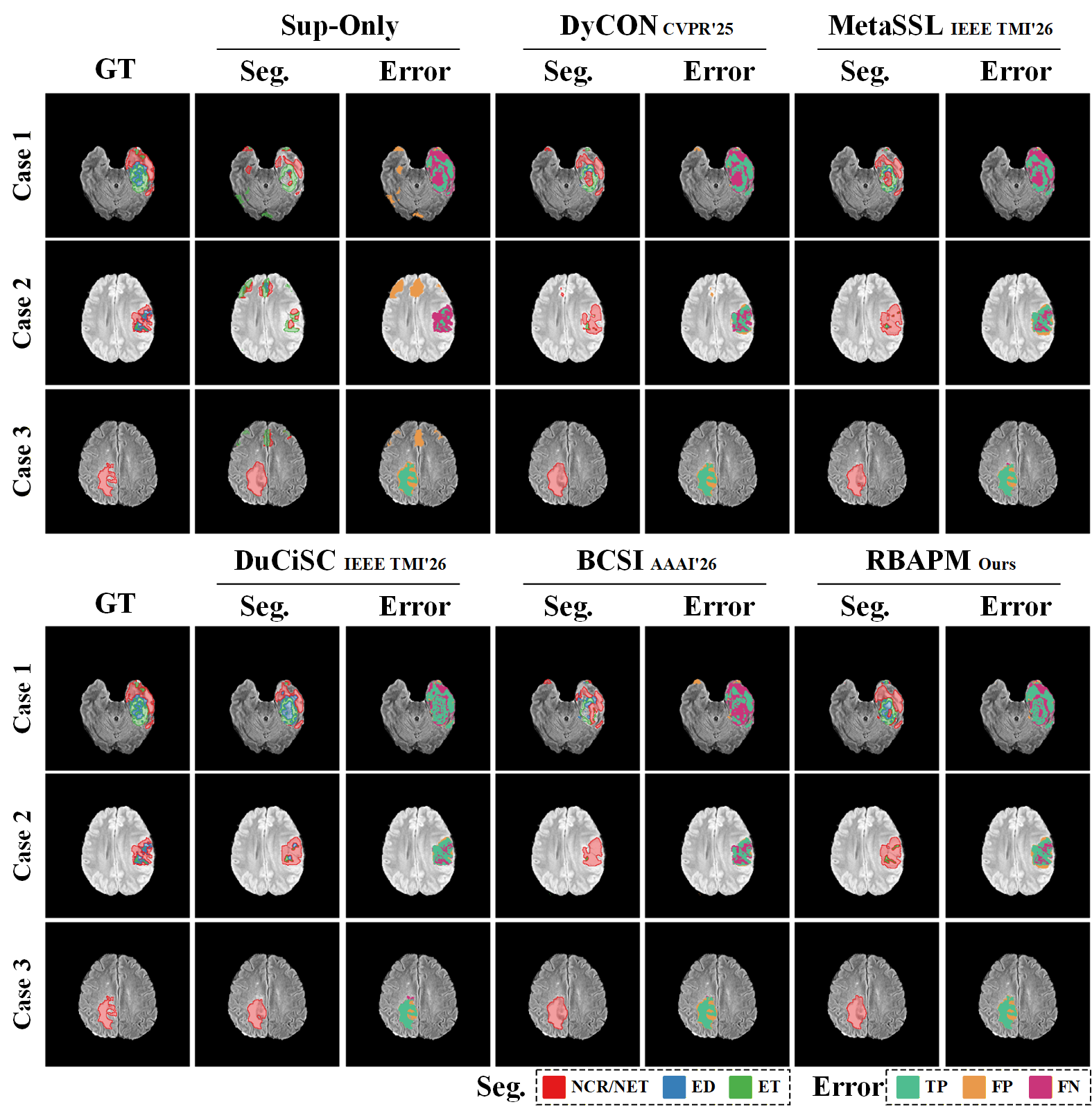}
	\caption{Qualitative comparison of all evaluated methods on
		MSD Brain Tumour with 10\% labeled data. Seg. shows the predicted
		NCR/NET, ED, and ET regions. Error maps indicate true-positive
		(TP), false-positive (FP), and false-negative (FN) voxels.}
	\label{fig:app_msd_brain_qual}
\end{figure*}

\begin{figure*}[t]
	\centering
	\includegraphics[width=\textwidth]
	{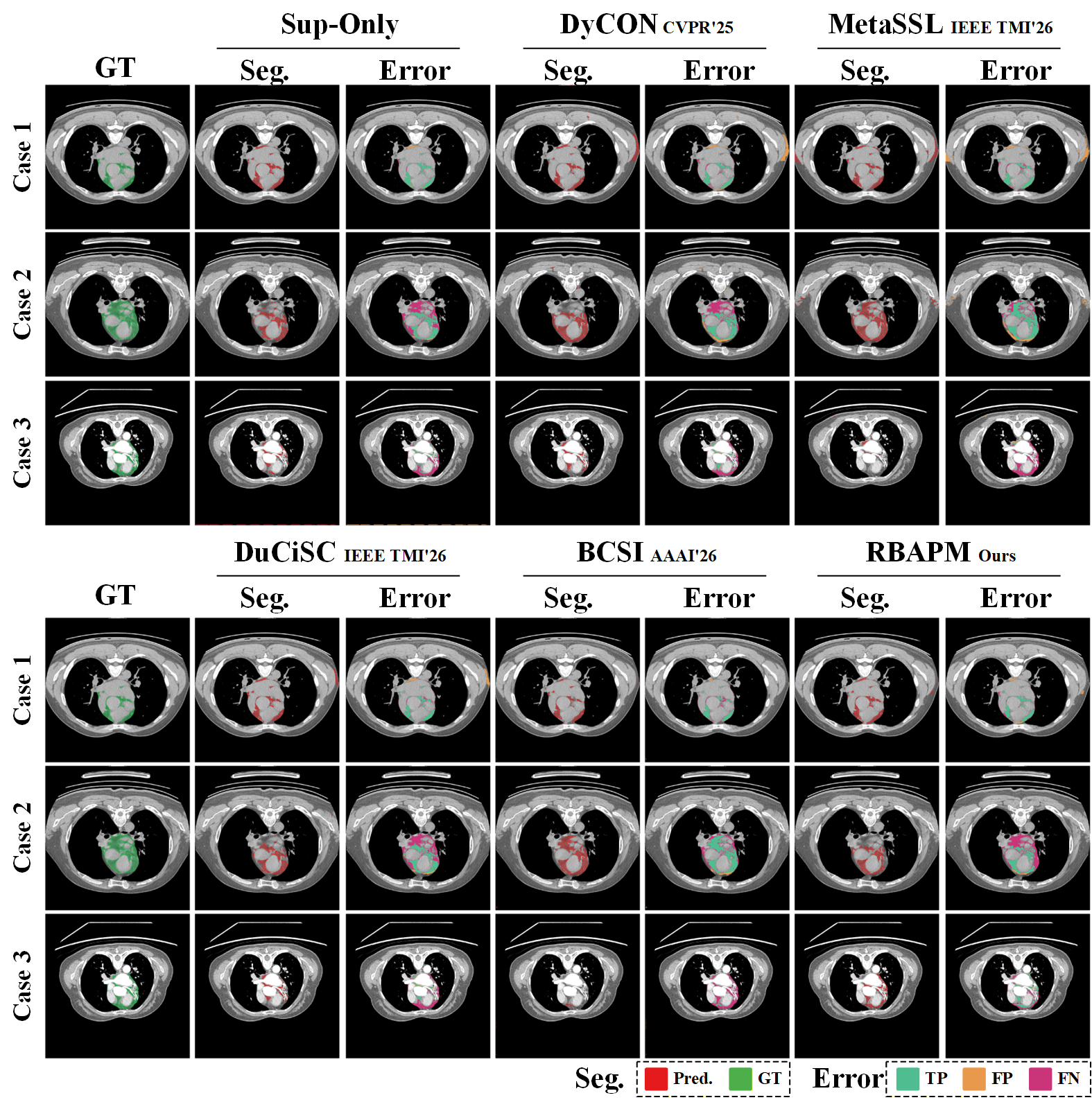}
	\caption{Qualitative comparison of all evaluated methods on the
		in-house EAT dataset with 10\% labeled data. Seg. overlays the
		prediction (Pred.) and ground truth (GT); error maps show TP, FP,
		and FN voxels.}
	\label{fig:app_eat_qual}
\end{figure*}

Figures~\ref{fig:app_brats19_qual}--\ref{fig:app_eat_qual}
compare all evaluated methods on representative cases under the 10\%
labeled setting. In the brain-tumor examples, RBAPM generally preserves
a more complete tumor extent, including small ET regions, with fewer
visible omissions and isolated false inclusions. For EAT and MSD Heart,
its predictions show closer spatial agreement with the thin or
weak-boundary targets in several cases. Remaining errors are mainly
observed around low-contrast boundaries and very small foreground
components.

\FloatBarrier

\subsection{Failure Cases and Limitations}
\label{app:failure_cases_and_limitations}

\begin{figure}[h]
	\centering
	\includegraphics[width=\columnwidth]
	{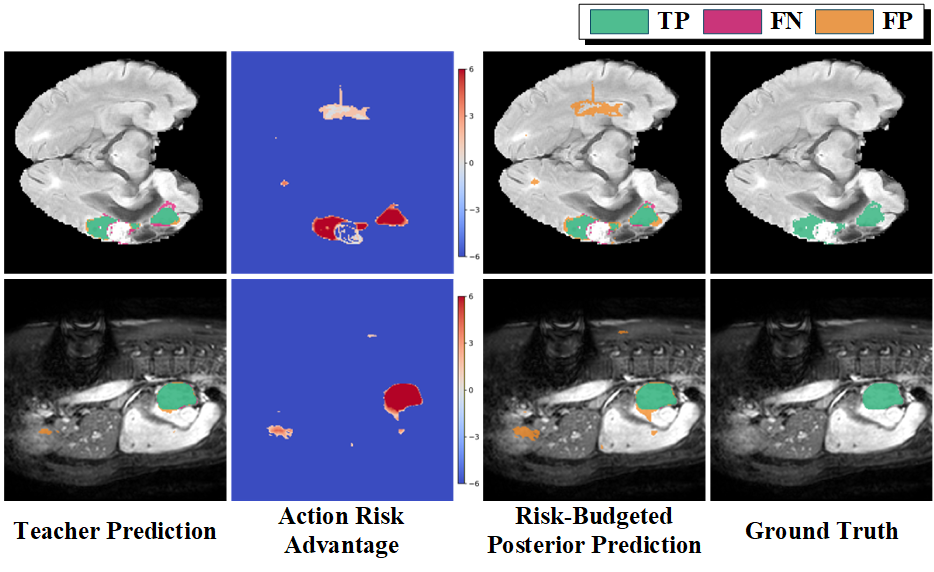}
	
	\caption{Illustrative failure cases of RBAPM.}
	\label{fig:app_failure_cases}
\end{figure}

\paragraph{Failure case analysis.}
Figure~\ref{fig:app_failure_cases} shows one example from MSD Brain Tumour and one from MSD Heart. In both examples, the action-aware class posterior recovers some foreground voxels omitted by the teacher. It also introduces false inclusions outside the reference segmentation, reducing slice Dice. The risk budget constrains the estimated inclusion cost in expectation, so false inclusions can remain after posterior inference.

\paragraph{Limitations.}
Overall, RBAPM provides an effective framework for regulating posterior
matching through class-conditional action risks, while several limitations
remain. The discretized prediction states may receive limited statistical
support for rare classes or infrequent states, and the resulting calibration
depends on how well the labeled subset represents the unlabeled data.
Moreover, the class-conditioned residual offsets empirically adjust a shared
scalar budget and do not provide per-class feasibility guarantees. Although
the labeled objective supplies geometric supervision, posterior inference
does not explicitly encode anatomical knowledge, which may leave some
off-target false inclusions unresolved. Future work could investigate more localized risk calibration and
anatomy-aware posterior inference to improve the reliability of correction
under sparse statistical support and ambiguous foreground evidence.

\end{document}